\documentclass[preprint,11pt,a4paper]{elsarticle}

\usepackage[a4paper,margin=2.5cm]{geometry}
\usepackage[T1]{fontenc}
\usepackage[utf8]{inputenc}
\usepackage{lmodern}
\usepackage{amsmath}
\usepackage{graphicx}
\usepackage{booktabs,array,tabularx}
\usepackage{listings}
\usepackage{xcolor}
\usepackage[hidelinks]{hyperref}
\usepackage{xurl}

\graphicspath{{figures/}}
\biboptions{sort&compress}
\lstdefinestyle{xmlsmall}{
  language=XML,
  basicstyle=\ttfamily\scriptsize,
  columns=fullflexible,
  keepspaces=true,
  breaklines=true,
  breakatwhitespace=true,
  showstringspaces=false,
  frame=single,
  rulecolor=\color{black!25},
  backgroundcolor=\color{black!3},
  xleftmargin=2pt,
  xrightmargin=2pt
}
\makeatletter
\def\ps@pprintTitle{%
  \let\@oddhead\@empty
  \let\@evenhead\@empty
  \def\@oddfoot{\footnotesize\itshape Preprint\hfill November 2026}%
  \let\@evenfoot\@oddfoot}
\makeatother

\begin{document}

\begin{frontmatter}

\title{Acquiring Formal Temporal-Abstraction and Therapy-Planning Knowledge from Free-Text Clinical Guidelines Using Large Language Models}

\author{Nevo Levi\corref{cor1}}
\ead{nevo13570@gmail.com}
\author{Yuval Shahar}
\cortext[cor1]{Corresponding author.}
\address{The Stein Faculty of Computer and Information Science, Ben-Gurion University of the Negev, Beer-Sheva, Israel}

\begin{abstract}
\textbf{Objective:} Guideline-based decision support requires the knowledge in free-text clinical guidelines to be converted into explicit, machine-comprehensible form. We developed and evaluated a language-model-assisted process for acquiring declarative temporal-abstraction knowledge, represented in the Temporal Abstraction Knowledge (TAK) language, and, in an exploratory extension, procedural knowledge represented as Asbru plans.

\textbf{Methods:} Language models author structured intermediate descriptions, which deterministic software converts into linked XML definitions and validates. We compared three organizations of TAK extraction requests (direct, independent ontological-type and sequential ontological-type extraction) and tested source preannotation, worked examples, domain retrieval, segmented concept discovery, semantic consolidation and guarded structural repair. Evaluation used an atrial-fibrillation (AF) protocol and a pre-eclampsia/eclampsia (PET) guideline with GPT-5.4 mini and Gemini 3.7 Flash, and measured completeness, structural correctness and clinical correctness separately against knowledge-engineered references.

\textbf{Results:} Mean TAK completeness was 73.9\% for direct, 85.5\% for independent and 82.0\% for sequential extraction; clinical correctness ranged from 86.5\% to 87.9\% and structural correctness from 96.9\% to 98.8\%. In a matched comparison, a combined sequential pipeline increased PET completeness from 82.3\% to 94.7\% (GPT-5.4 mini) and from 68.8\% to 83.7\% (Gemini), with higher clinical and lower structural correctness, at higher cost. An exploratory Asbru revision raised structurally valid plans from 12/54 to 46/54, with unchanged completeness.

\textbf{Conclusions:} Language-model authoring combined with deterministic construction can acquire reviewable temporal-abstraction definitions and procedural plan structures from free-text guidelines. Knowledge recovery, formal validity and clinical fidelity must be evaluated separately, and expert verification remains necessary.
\end{abstract}


\end{frontmatter}

\section{Introduction}\label{sec:intro}

Managing chronic and recurrent conditions involves repeated observations, interpretation of changes over time, and coordinated treatment and monitoring. A decision can depend on the patient's current state, previous treatments and the duration or recurrence of a finding. Clinical practice guidelines organize evidence and expert judgment into recommendations for such decisions, and applying those recommendations consistently over time is one motivation for guideline-based clinical decision-support systems \cite{peleg2013,shalom2015}. Guideline-application engines, such as PICARD for continuous care and e-Picard for episodic guideline application, relate recommendations to an evolving patient record \cite{shalom2016,shalom2015,benShahar2026}. Before an engine can apply a guideline, however, the knowledge in its prose, tables and flowcharts must be made explicit in a representation that the engine can interpret. A textual recommendation may depend on a definition elsewhere, a qualifier in a table or a temporal relationship between repeated measurements. Recognizing the names of measurements and treatments is therefore only part of the acquisition task: their meaning, context and dependencies must also be represented \cite{peleg2013,latoszek2010}.

Two complementary types of knowledge are required. \emph{Declarative knowledge} defines clinical concepts and the relationships used to interpret observations. Temporal Abstraction Knowledge (TAK) expresses definitions for deriving higher-level states, changes and patterns from time-stamped data within the Knowledge-Based Temporal Abstraction (KBTA) framework \cite{shahar1997}, and supplies the knowledge needed by the temporal-abstraction Mediator \cite{boaz2005}. \emph{Procedural knowledge} specifies what to do, when it is applicable and how activities are organized over time. Asbru, a language for hierarchical, time-oriented plans, can express actions, subplans, alternatives, repetition and conditions for starting, interrupting and completing a plan \cite{miksch1997,shahar1998}.

A short example from the pre-eclampsia guideline used in this study shows both kinds of knowledge and the link between them. Among the criteria for severe pre-eclampsia, the guideline lists a blood pressure of 160\,mmHg systolic or 110\,mmHg diastolic or higher on two occasions at least six hours apart while the patient is on bed rest, and it recommends magnesium sulfate to prevent seizures in women with severe pre-eclampsia \cite{acog2002}. The first statement is declarative. It requires raw blood-pressure measurements, a state that classifies a reading as severe-range, and a temporal pattern that recognizes two such readings at least six hours apart within a bed-rest context. The second statement is procedural: it calls for an action, seizure prophylaxis with magnesium sulfate, whose applicability depends on that declarative abstraction. Acquiring the guideline therefore means recovering both parts and the dependency between them, not only recognizing the terms \emph{blood pressure} and \emph{magnesium sulfate}.

Earlier temporal-knowledge tools, the Digital Electronic Guideline Library (DeGeL) and the Gesher authoring environment support structured entry and collaborative formalization \cite{shahar1999,shahar2004,hatsek2010}. These tools organize the work, but clinical interpretation and the completion of formal dependencies still require knowledge engineering. Large language models (LLMs) offer a means of producing an initial structured representation from the source text, and recent work on clinical decision trees, guideline graphs and executable rules demonstrates the potential of this approach \cite{zhu2024,guptaNICE2026,kilic2026}. The problem addressed here is how to organize that acquisition process for interconnected temporal-abstraction definitions and treatment plans, and how to determine what the resulting artifacts contain and how well they preserve the intended knowledge.

Our objective was to develop and evaluate a practical process for acquiring formal temporal-abstraction knowledge, represented as TAK, and procedural therapy-planning knowledge, represented as Asbru, from free-text clinical protocols. The target is a knowledge base that can be checked before use, with each definition linked to the source passage it came from and to the definitions it depends on. The main comparative evaluation concerns TAK; the Asbru extension is exploratory. The experiments use smaller hosted models whose cost permits repeated runs; they do not seek to establish the maximum capability of current frontier models.

The architecture separates \emph{model authoring} from \emph{deterministic construction and validation}. For TAK, we compare three ways of organizing authoring requests over the ontological types of the KBTA ontology: all types in one request (direct extraction), each type independently of the others (independent ontological-type extraction), or a sequence of stages whose later requests reuse earlier definitions (sequential ontological-type extraction). Optional support highlights relevant source passages, supplies worked examples or retrieved records, and splits concept discovery into shorter passages; later steps consolidate overlapping definitions and propose repairs that are checked against formal constraints. The main research questions are:
\begin{enumerate}
\item[RQ1.] How do direct, independent and sequential ontological-type extraction differ in the amount and quality of TAK they produce?
\item[RQ2.] Within the sequential pipeline, how do source preannotation, worked examples, retrieved context, segmented concept discovery and guarded structural repair affect the resulting knowledge base?
\item[RQ3.] How does combining selected additions change completeness, correctness and cost relative to a matched sequential reference?
\end{enumerate}
Two exploratory questions (EQ1 and EQ2) concern whether consolidation can reduce overlapping definitions without losing their meaning, and whether an additional informed-authoring revision improves Asbru plan libraries.

The contributions of this work are (i) an inspectable acquisition and construction workflow that connects language-model authoring to TAK XML construction, dependency checks and source-quotation review, with an exploratory path to Asbru plan construction; (ii) a reference-based evaluation that separates knowledge presence from structural and clinical correctness; and (iii) empirical evidence of the tradeoffs among extraction organizations, contextual support and postprocessing, including their costs. The computational contribution adapts existing laboratory representations and software rather than introducing a new temporal-abstraction ontology.

Section~\ref{sec:background} introduces the target representations and related work. Section~\ref{sec:methods} describes the pipeline and Section~\ref{sec:evaluation} the data, measures and experiments. Section~\ref{sec:results} reports the results, and Section~\ref{sec:discussion} discusses them, their limitations and future work. The supplementary material describes the source documents, gives the detailed results for every protocol--model combination, and shows examples of acquired XML and of the review interface.

\section{Background and related work}\label{sec:background}

\subsection{From guidelines to computer-interpretable knowledge}

Clinical practice guidelines are usually written for human readers, with conditions distributed across prose, tables, footnotes and related sections. Computer-interpretable guidelines (CIGs) make the connections explicit, but differ in their level of formality: a semantically marked passage identifies a knowledge role without necessarily defining its logic, a structured rule makes the logic more explicit, and an executable representation must also satisfy an engine's data and operational requirements. DeGeL supports this progression through coexisting free-text, semi-structured, semi-formal and formal representations \cite{shahar2004}. CIG languages such as Asbru, EON, GLIF, GUIDE, PRODIGY and PROforma share requirements for plans, conditions, patient data and medical concepts \cite{peleg2003}, and their use involves integration, verification, execution, maintenance and knowledge sharing \cite{peleg2013}. Selecting a language establishes the target representation but does not solve the problem of acquiring its content.

In the DeGeL/Gesher approach, clinical experts interpret the source, clinical editors associate passages with knowledge roles, and knowledge engineers complete formal expressions and dependencies; Gesher combines procedural and declarative authoring in a graphical environment \cite{hatsek2010}. Evaluation of collaborative specification showed that reconstructing the source's plans and roles was feasible, while correctness depended on understanding the target ontology \cite{shalom2008}. Much of the required knowledge is implicit: when an expert team specified a clinical guideline formally, only 134 of the 278 elements of its consensus specification (48.2\%) could be traced to the source text; the remainder was knowledge that the experts supplied \cite{hatsek2010}.

\subsection{Knowledge-based temporal abstraction and TAK}

Clinical records contain time-stamped observations and events, whereas reasoning often concerns higher-level statements such as a persistent abnormal state, a rising trend or recurrent episodes. The KBTA framework derives interval-based concepts from such data through temporal-context restriction, vertical and horizontal temporal inference, temporal interpolation and temporal-pattern matching \cite{shahar1997}. These mechanisms use four kinds of domain knowledge: structural relations among parameters and events, classification rules, temporal-semantic properties, and temporal-dynamic knowledge governing persistence and interpolation. Separating this knowledge from the inference mechanisms allows the same framework to serve different domains \cite{shahar1997,shahar1996}. The acquisition task studied here precedes inference: the model acquires the domain knowledge from protocol text and expresses it as TAK, the declarative representation used by the Mediator \cite{boaz2005}. The output defines observations, abstractions, contexts and temporal relationships; it does not contain conclusions about individual patients.

The TAK XML schema, supplied with documentation and earlier knowledge-engineering examples by our research group, specializes its root entity into concepts, events and contexts. Concepts include raw numeric, ordinal, nominal, Boolean and date/time observations, and abstract states, gradients, trends, rates and patterns. Identifiers connect the knowledge base: an abstraction refers to its inputs through \texttt{derived-from} references, a context identifies its inducers and clippers, and a pattern references its components. A blood-pressure reading is distinct from a high-blood-pressure state, which requires a classification rule and may depend on context. Local persistence extends an observation's validity through \texttt{good-before} and \texttt{good-after} durations, while global persistence controls interpolation between existing intervals. TAK also defines six temporal-semantic properties (concatenable, downward-hereditary, gestalt, solid, and forward- and backward-diffusive) \cite{shahar1997}. Contexts specify the circumstances in which an abstraction is interpreted; a context-specific variant is an alternative definition of the same concept. Patterns combine aliased components with value, time and duration constraints, pairwise ordering or separation constraints, periodic constraints and an output definition.

Consider a schematic requirement in a treatment context: a systolic-blood-pressure observation remains applicable for 24 hours; values of at least 140\,mmHg are classified as \texttt{HIGH}; and two high episodes, each lasting at least two days and separated by at most 14 days, form a recurrent pattern. In shorthand (durations in ISO 8601 notation; these illustrative values are not taken from either study protocol):
\begin{lstlisting}[language={},basicstyle=\ttfamily\footnotesize,frame=none,backgroundcolor=\color{black!3}]
sbp: numeric_raw, unit=mmHg, good_after=P1D
high_sbp: state, derived_from=[sbp], necessary_context=[treatment]
  mapping: sbp >= 140 -> HIGH
recurrent_high: pattern
  h1: high_sbp=HIGH, min_duration=P2D
  h2: high_sbp=HIGH, min_duration=P2D
  gap: 0 <= h2.start-h1.end <= P14D
  output: true, interval=[h1.start,h2.end]
\end{lstlisting}
The state depends directly on the observation, and the pattern depends on two aliased uses of the state. Context restriction, classification and pattern matching each contribute a different part of the interpretation. Deterministic construction can organize and serialize these definitions, but it cannot supply an absent threshold or recurrence rule; that is the authoring task.

\subsection{Asbru and procedural knowledge}

Asbru represents procedural knowledge as hierarchical, time-oriented skeletal plans \cite{miksch1997,shahar1998}. A plan combines intentions, lifecycle conditions, a body of actions or subplans, and temporal annotations. Filter conditions constrain applicability, setup conditions describe requirements before execution, suspend and reactivate conditions govern interruption, and abort and complete conditions distinguish termination from successful completion. The body organizes sequential, concurrent or conditionally selected work; calls reuse other plans, cyclic structures express repetition, and synchronization rules determine which subplans must finish before progression. TAK supplies declarative conditions, such as sustained states and recurrent patterns, while procedural plans specify what to do when those conditions apply. In both PICARD and e-Picard, plan conditions refer to temporal abstractions derived from time-stamped data \cite{shalom2016,benShahar2026}; acquired knowledge therefore has two consumers, the temporal-reasoning component and the plan engine. MobiGuide used such formal knowledge for personalized support in atrial fibrillation and gestational diabetes \cite{peleg2017}. Standards such as the HL7 Clinical Practice Guidelines Implementation Guide, the FHIR PlanDefinition resource, Clinical Quality Language and the WHO SMART Guidelines address related steps from narrative recommendations to computable artifacts \cite{hl7cpg2024,hl7plan2023,hl7cql2026,whoSMART,whoDAK2022}; this study did not convert its outputs to these formats.

\subsection{Related work on automated formalization}

TAK-specific authoring support preceded current language models: a Prot\'eg\'e-based tool guided physicians and knowledge engineers through entry of previously elicited temporal-abstraction knowledge \cite{shahar1999}. The present task begins earlier, with discovery of that knowledge in the protocol. Information-extraction systems also automated parts of formalization before LLMs; Kaiser and colleagues used intermediate, source-linked structures to acquire treatment-process information and reused formal content associated with unchanged text when guidelines were revised \cite{kaiser2007,kaiser2009}.

With LLMs, few-shot extraction of clinical spans, categories and relations has been demonstrated \cite{agrawal2022,brown2020}. Text2MDT compared end-to-end generation and three-subtask pipelines for medical decision trees \cite{zhu2024}; He and colleagues investigated linearizations for generative decision-rule extraction \cite{he2024}; and Hou and colleagues separated the generation of an if-else structure from its clinical content \cite{hou2025}. CPGPrompt represented guidelines as trees traversed by a language model during patient-case evaluation \cite{deng2026}. Gupta and colleagues used inspectable intermediate representations to convert guidelines of the UK National Institute for Health and Care Excellence (NICE) into executable models \cite{guptaNICE2026}, and Guideline2Graph used decomposition and interface constraints to maintain continuity in a guideline graph \cite{kilic2026}. A formalization of the STOPP/START criteria combined entity extraction, terminology mapping, retrieval-augmented generation (RAG) and rule construction \cite{adrouji2025}, and extraction into structured clinical arguments has also been investigated \cite{blouin2026}. In business-process modeling, which also recovers activities, decisions and ordering from text, Kourani and colleagues evaluated LLMs and correction strategies \cite{kourani2024}. Together these studies make representation and decomposition explicit design choices; they do not establish that additional stages invariably improve accuracy, and their target structures and outcome measures differ from TAK.

Several properties of current models shape the methods used here. Models can produce fluent content that their input does not support \cite{ji2023}; they use long inputs non-uniformly, using information in the middle of a long context less reliably \cite{liu2024}; their output varies between calls \cite{hsu2025}; and when used as judges they can agree with human preferences while showing biases, including a preference for outputs resembling their own \cite{zheng2023,panickssery2024}. RAG supplements the model at inference time with material from an external collection \cite{lewis2020}, but retrieved context does not guarantee correct interpretation. Reviews of authoring methods \cite{khodambashi2015} and reporting guidelines for LLM and clinical information-extraction studies \cite{gallifant2025,reichenpfader2026} emphasize explicit model identity, inputs, assessment units and limitations.

The gap addressed by this study is therefore specific: a practical, source-linked process for acquiring an interconnected temporal-abstraction knowledge base from protocol text, evaluated against TAK structural requirements, the protocol and externally checked reference knowledge, with an exploratory extension to procedural plans.

\section{Methods}\label{sec:methods}

\subsection{Pipeline overview and authoring policy}\label{sec:authoring-policy}

\begin{figure}[tbp]
\centering
\includegraphics[width=0.82\textwidth]{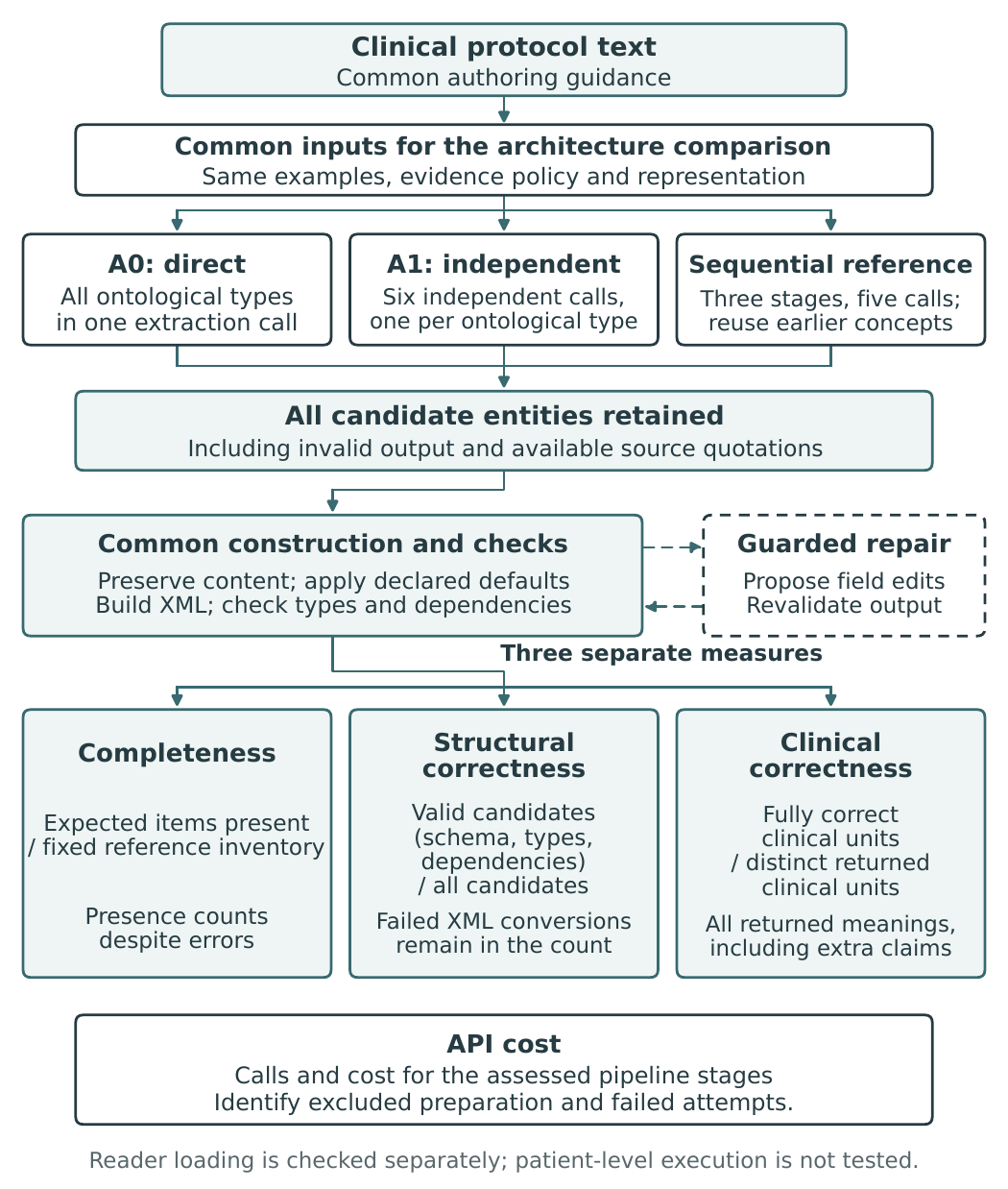}
\caption{TAK acquisition and assessment. Completeness measures how many expected reference items are represented; structural correctness measures formal validity and dependencies; clinical correctness assesses generated meanings against the protocol and externally checked reference knowledge. The same completion policy applies to all TAK comparisons. Invalid candidates in assessed outputs remain in the evaluation.}
\label{fig:pipeline}
\end{figure}

The pipeline (Fig.~\ref{fig:pipeline}) takes protocol text and representation guidance as input, obtains a structured intermediate description from the model, constructs linked TAK XML entities, and evaluates their content and validity. The intermediate representation is a set of structured records describing the proposed entities before their conversion to XML. Each proposed TAK entity is called a \emph{candidate}, whether or not it passes validation. Applying the acquired definitions to patient measurements is a separate task for the Mediator.

All TAK conditions use the same protocol-first authoring policy. Explicit protocol recommendations take precedence. When the representation requires clinical information that the protocol leaves implicit, the model may complete it from the general medical knowledge it acquired during training or, in retrieval conditions, from records retrieved from a fixed collection of public clinical references and vocabularies (Section~\ref{sec:retrieval}). This permission applies to all TAK comparisons alike. It does not permit replacing an explicit recommendation with a different one. The instructions cover units, thresholds, persistence, recurring events and timing constraints. Clinical assessment checks the resulting definitions against the protocol and the reference knowledge (Section~\ref{sec:reference}); a plausible completion is not accepted merely because a model supplied it.

Evidence quotations from the protocol are requested in every condition. They help a reviewer locate the relevant text, but they do not establish that every generated field follows from that text, and the pipeline does not assign a verified source/model/retrieval provenance tag to every completed field. Generic instructions and neutral examples are shared across protocols; assessment inventories, reference TAKs and grading results are not supplied to the extraction models. For example, a guideline may require an action when a patient has ``mild anemia'' without defining that abstraction. The model may propose the missing definition, but a generated threshold still requires clinical assessment; retaining ``mild anemia'' only as a nominal input would record a clinical assessment without supplying the abstraction rule by which the Mediator could infer that state from measurements.

\subsection{Existing laboratory resources}

The TAK and Asbru schemas, TAK schema documentation, Mediator software and previous knowledge-engineering examples were existing resources of our research group. Dr. Erez Shalom provided the official TAK and Asbru schemas and a set of expert Asbru plans for PET; additional TAK materials originated in earlier projects of the group. The intermediate representation drew on the earlier representations and was adapted to the schema and to the requirements of this pipeline. The work reported here concerns the acquisition workflow, prompt design, integration of the support and postprocessing techniques, construction of study-specific references and evaluation, rather than the underlying TAK or Asbru formalisms.

\subsection{Extraction organization}\label{sec:organization}

Every architecture returns the same intermediate representation for six ontological types of the KBTA ontology as represented in TAK \cite{shahar1997}: raw concepts, states, events, trends, contexts and patterns. The types define how requests are grouped; they are not six disjoint top-level schema classes, since states and patterns, for example, belong to the broader concept class. All requests receive the complete guidance for all six types and the same minimal examples; a request for one type may include that type's necessary dependencies. No minimum entity count is imposed.

\textbf{Direct extraction (A0)} requests all six ontological types in one call. \textbf{Independent ontological-type extraction (A1)} extracts each ontological type from the text independently of the other types: it makes six requests, each receiving the whole source and none receiving another request's output, and each authors its own required dependencies with locally scoped identifiers. \textbf{Sequential ontological-type extraction} operates as a sequence of three stages comprising five requests. It first requests raw concepts; then states, events and trends in three requests that receive the accumulated concept inventory; and finally contexts and patterns together in a fifth request that receives the complete data layer (the available concepts, states, events and trends). Every stage also receives the whole source. Compared with A1, sequential extraction changes both what each request receives and how requests are grouped, so the comparison is between complete processes; it does not isolate the effect of passing earlier definitions to later stages.

The \emph{sequential reference} uses minimal examples and evidence quotations, without preannotation, retrieval, segmentation or repair. Minimal guidance retains neutral field illustrations and counterexamples but omits the additional worked-example pack.

\subsection{Contextual support}\label{sec:support}

\paragraph{Worked examples} \emph{Compact examples} add a fixed, neutral worked-example pack shared by both protocols and models; it contains no target answers or previous target outputs. One example starts from the illustrative sentence ``Fever is temperature $\geq 38$ degrees'' and defines a \texttt{Fever\_State} derived from a \texttt{BODY\_TEMPERATURE} concept, with two adjacent mapping ranges, labels below and at or above 38, and the sentence retained as evidence.

\paragraph{Preannotation} \emph{Automatic preannotation} scans the source with fixed text rules for measurements, numerical comparisons, units, temporal expressions, negation, conditional clauses and lists. It records matching source spans and possible logical or dependency links without making a model call. \emph{GPT-5.4 preannotation} uses GPT-5.4 (\nolinkurl{gpt-5.4-2026-03-05}, medium reasoning) in two preparation passes per protocol to produce and review a source-linked attention map. Each map is prepared once, reused across models and repetitions, and supplied in full at every stage. It contains source spans and notes rather than final TAK identifiers, XML or assessment answers.

\paragraph{Domain retrieval}\label{sec:retrieval} Retrieval-augmented generation, labeled \emph{domain retrieval}, uses a fixed collection assembled from public clinical protocols, reference material and vocabularies, which provides terminology, unit, medication, modeling and clinical context. The aim was broad applicability, not a collection tailored to the two evaluation protocols; the collection did not change between experiments, and related clinical content was not deliberately excluded. Retrieval is deterministic and makes no generation-model calls. For each authoring stage, a query combines protocol terms, fixed stage cue words and available terminology codes or normalized units. Records are ranked by BM25 \cite{robertson2009}, refined by alias, code and unit matching and a stage-eligibility filter. Each protocol term contributes at most five occurrences to the query, and up to eight top-ranked records, within a 14,000-character limit, are supplied as additional context. Embedding-based search is not used. External material may support an implicit value or condition, but does not override an explicit protocol recommendation.

\paragraph{Segmented concept discovery} \emph{Segmented concept discovery} divides the prepared PET text into smaller passages for the initial raw-concept requests only. Paragraph-aware segments target 4,000 or 8,000 characters with a 200-character overlap, yielding eight or four discovery requests; the four later requests receive the whole source and the combined concept inventory. The prepared PET text contains about 26,000 characters (roughly 6,200 tokens) and the AF text about 3,000, so either fits comfortably in a single request; segmentation does not overcome a length limit. Its motivation is that models can use content in the middle of a long input less reliably \cite{liu2024}, so asking for concepts from shorter passages may find more of them. Each returned data entity receives a deterministic identity, and references are remapped within their originating scope; definitions are not merged merely because their names match. AF remains whole-document at either size.

\subsection{XML conversion and validation}\label{sec:construction}

A deterministic XML-conversion step encodes the authored fields (values, operators, dependencies, contexts and temporal constraints) in the TAK schema without another model call. Missing or empty persistence settings imply no additional extension or gap bridging; these are software conventions, not extracted clinical facts, and omission of a source-required persistence condition remains a clinical defect. The temporal-semantic properties were outside the acquisition task: the intermediate representation does not request them, so the converter writes the default value declared in the TAK schema, \texttt{true}, for all six, as in every raw concept of the earlier AF/OAC TAK references; these defaults were not assessed.

Candidate enumeration precedes validation, and unrenderable candidates remain in the denominator without suppressing unrelated entities. Checks cover the TAK XML Schema Definition (XSD), value and type constraints, identifiers, references and valid dependencies. The group's schema files contain declarations that standard XML Schema processors reject, such as attributes that are both required and given a default value; validation therefore uses a corrected copy in which such attributes are optional with the same defaults and the numeric and string operand elements are explicitly typed. A1 branches retain separate reference scopes; export into disjoint namespaces preserved the original A1 outputs' validation decisions, but such remapping does not reconcile semantically overlapping definitions. Loading by the Mediator's XML reader is a separate check of individual XML deserialization, not joint inference on patient records.

\subsection{Semantic consolidation}\label{sec:consolidation-method}

Independent requests can each recreate a dependency, leaving overlapping or conflicting definitions in the combined inventory, and the same problem can arise in segmented discovery. Identifier remapping resolves naming collisions but does not decide whether two definitions mean the same thing. In semantic consolidation, the extraction model receives the full source, the generated definitions, notes and references, without assessment material. It selects an existing canonical definition for each proposed semantic duplicate group, considering units, domains, conditions, timing and incoming references rather than names alone; the canonical payload is retained and references are redirected. This does not synthesize rules or translate value codes, although redirection can change meaning. In the exploratory pilot on independent extraction, all proposed groups were applied without review filtering or rollback. In the final combined pipeline, conflicting or otherwise unexecutable proposals left the inventory unchanged.

\subsection{Guarded structural repair}\label{sec:repair-method}

One repair request is made to the model that generated a parent output. It receives the full source, the exact parent, the matching authoring guide, the TAK XSD, a dependency table and the structural diagnostics. It may propose up to 24 field edits consistent with the protocol and authoring guide, but cannot add or delete candidates, change identities or replace evidence. Edits are applied together to a copy and checked with the same conversion and validation procedures as the parent. The transaction is rejected if it invalidates a previously valid candidate or introduces a new formal error; rejection leaves the parent unchanged. Accepted edits still undergo clinical assessment, because structural acceptance does not establish source fidelity.

\subsection{Review interface}

\begin{figure}[tbp]
\centering
\includegraphics[width=\textwidth]{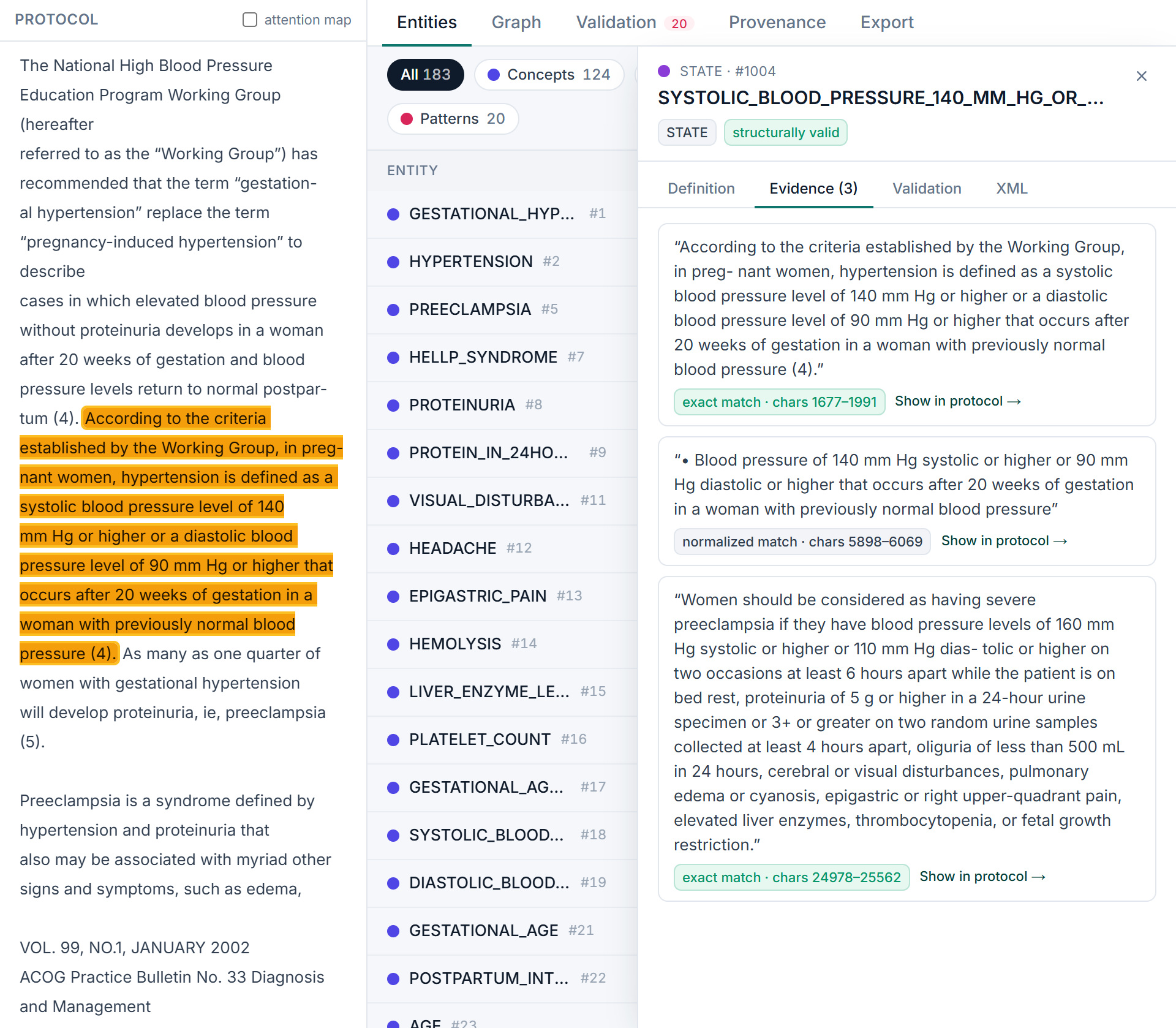}
\caption{Candidate review with protocol quotations. The interface places the source beside a constructed state and displays quotation matches, the structural verdict and tabs for its definition and XML.}
\label{fig:ui}
\end{figure}

The review interface displays generated candidates alongside the protocol, source quotations, structural findings and rendered XML (Fig.~\ref{fig:ui}); invalid candidates remain visible for inspection. A run-configuration screen exposes request organization, preannotation, domain retrieval, discovery segment size, consolidation and repair as selectable settings (Supplementary Fig.~\ref{fig:ui-config}).

\subsection{Exploratory Asbru construction}\label{sec:asbru-construction}

The Asbru extension follows the same separation between authoring, construction and checking. It uses the revised V4 Asbru schema of the research group as its source specification, with a validation compatibility profile that corrects declaration and inheritance defects needed by standard schema processors. The bounded intermediate representation supports clinical steps, calls, compositions, branches and recurrence. A deterministic conversion step encodes the authored content and lifts nested bodies into scoped helper plans. Intentions and clinical predicates remain readable text rather than executable TAK expressions. In Asbru, whether a step must finish before its parent plan can complete is a different matter from how strongly a guideline recommends that step \cite{shahar1998}, and a guideline need not state the representation's completion or synchronization policy. \emph{Informed-authoring guidance} therefore permits the procedural choices needed to express timing, completion and coordination, while requiring preservation of clinical qualifications.

\section{Evaluation}\label{sec:evaluation}

\subsection{Data}\label{sec:data}

Initial system development used three other documents: a longer protocol for oral anticoagulation (OAC) in patients with AF, referred to as the AF/OAC protocol; the personalized prevention programme (PPP) of CARAMEL, a European Union research project in which the research group participates \cite{caramelProtocol}; and an inpatient insulin protocol for hospitalized patients with type 2 diabetes \cite{insulinProtocol}. The AF/OAC document is a narrative version, prepared with language-model assistance and checked manually against the source, of an AF oral-anticoagulation workflow flowchart from a project of the research group \cite{afOacProtocol}; the flowchart's anticoagulation logic is based on the European Society of Cardiology (ESC) guideline \cite{vanGelder2024}, implemented as local decision rules. Bruria Ben Shahar, who worked on the knowledge engineering of that protocol, supplied the flowchart and the insulin protocol together with their TAK references.

The comparative evaluation used two other documents. The AF source is a short, undated, mixed Hebrew--English ward protocol, \emph{Approach to Atrial Fibrillation}, from Herzfeld Geriatric Medical Center, obtained through the research group's joint project with that center \cite{afShortProtocol}. It is a separate document, not a shortened version of the development AF/OAC protocol, and combines assessment, laboratory and vital-sign interpretations, medication options and dose tables, and Hebrew ward-workflow instructions. PET is the guideline \emph{Diagnosis and Management of Preeclampsia and Eclampsia}, Practice Bulletin No.~33 of the American College of Obstetricians and Gynecologists (ACOG), January 2002 \cite{acog2002}, which supplies diagnostic, monitoring and management recommendations with temporal and contextual qualifications. PET is a historical source used to evaluate knowledge acquisition; its inclusion does not endorse its recommendations as current care. Every condition for a given document received the same prepared text: administrative front matter was removed from AF and the trailing bibliography from PET, with clinical wording and language preserved. The inputs were protocol documents, not patient records. Supplementary \ref{app:sources} summarizes both documents.

\subsection{Development and comparison sequence}\label{sec:development}

Prompt engineering was part of system development. Reviewing outputs from the development protocols exposed ambiguous instructions and recurring interpretation errors, which informed the common authoring guide, pipeline order, validation and repair logic used in the initial comparisons. The study therefore compares specified changes to a developed baseline, not the gain over an untuned prompt. The short AF and PET protocols were not used in this initial development work, and sequential extraction was chosen as the reference for the additions largely in advance, because its shared concept inventory fitted the intended dependency-sharing workflow. After the initial AF/PET comparisons, their results informed the choice of techniques for the combined configuration, and the outputs of independent extraction motivated the exploratory consolidation step; the Asbru guidance was developed after examining the AF/PET plan outputs (Section~\ref{sec:eq2}). The later comparisons therefore assess revisions on the studied documents, not generalization to unseen guidelines.

\subsection{Reference knowledge}\label{sec:reference}

The first author constructed the reference TAK knowledge as the study's knowledge engineer, using the protocol text and, where it left a value implicit, standard clinical definitions from published guidelines, such as the platelet and liver-enzyme criteria of the later ACOG guideline on pre-eclampsia \cite{acog2020}. Bruria Ben Shahar's TAK references for the longer AF/OAC protocol served as the basis for the TAK references of the short AF document. For PET, Dr. Erez Shalom's expert Asbru plans played the same role for the procedural references; they were written for a related but not identical pre-eclampsia protocol, so their plan decomposition and some clinical and timing details differ from the evaluated text. There were no earlier Asbru plans for AF and no earlier TAK references for PET; those parts were constructed for this study. The earlier materials were adapted to the evaluated sources and checked, and neither collection was used verbatim as the evaluation answer. The AF TAK reference and the PET procedural reference thus build largely on knowledge bases authored by two experienced knowledge engineers of the research group. The reference is knowledge-engineered and externally checked, rather than an independently adjudicated clinical gold standard.

The reference inventories define the expected meanings used for completeness: 87 AF and 109 PET TAK items, and 33 AF and 43 PET procedural items. They are not counts of files in the earlier materials or of entities generated by the models; a generated plan may represent several procedural items, and several entities may jointly represent one item. A correct result need not reproduce the reference's identifiers, entity count or XML structure. The assessment accepts alternative representations that preserve the clinical meaning, qualifications, context and temporal relationships; for example, a conjunction may be expressed directly in a composite definition or through an intermediate state. Conversely, splitting or merging entities does not justify dropping a prerequisite or changing the temporal scope.

\subsection{Measures}\label{sec:measures}

The three measures have different denominators:
{\small
\begin{align*}
\mathrm{Completeness} &= 100\times\frac{\text{distinct expected items represented}}{\text{items in the reference inventory}},\\
\mathrm{Structural\ correctness} &= 100\times\frac{\text{valid candidates with valid dependencies}}{\text{candidate occurrences in the assessed output}},\\
\mathrm{Clinical\ correctness} &= 100\times\frac{\text{fully correct clinical units}}{\text{distinct returned clinical units}}.
\end{align*}}

\emph{Completeness} measures coverage by recognizable content: whether each expected meaning is represented somewhere in the returned knowledge base. Each item counts once, even when several entities represent it, and identifiable content counts despite an incorrect dose, threshold, logic or syntax. \emph{Structural correctness} is determined by automated rules: schema conformance, value and type constraints and dependency validity. Unrenderable candidates remain in the denominator, and a locally valid entity fails through an invalid dependency. \emph{Clinical correctness} is computed over the meanings actually returned. A unit is one expected meaning or one distinct additional clinical proposition; additional propositions enter its denominator without increasing completeness. All substantive variants of a unit are assessed together, so a correct note cannot cancel a contradictory formal condition. Assessment considers identity, doses, thresholds, units, polarity, logic, context and timing. A missing necessary prerequisite, false exhaustive definition or altered temporal relationship prevents full credit, whereas a formal defect does not by itself prevent clinical credit when the intended meaning is unambiguous. Fully correct means faithful to the protocol and the externally checked reference knowledge; a completion receives credit when justified by this basis and consistent with the protocol, and plausibility alone is insufficient. Thus, a recognizable treatment with an incorrect dose counts as present while failing clinical correctness, and a faithful definition in malformed XML remains clinically assessable while failing structure. A high completeness score does not imply that the same proportion of expected knowledge is both correct and usable, and multiplying the three scores does not give that joint proportion.

\subsection{Assessment procedure}\label{sec:assessment}

Completeness assessment began with rule-based matching against the reference TAKs. GPT-5.6 Sol (\nolinkurl{gpt-5.6-sol}) checked semantic matches and assessed clinical correctness against the protocol and reference knowledge, including the meaning of the represented relationships and supplied values. Schema conformance, type constraints and dependency validity were evaluated exclusively by deterministic checks. The same assessment model and instructions were used across conditions, and the assessor was not told the generating model or experimental condition; differences in output structure could still reveal aspects of a condition. The first author, working as a knowledge engineer, was the sole human reviewer and manually examined the intermediate TAK tables of every protocol--model--configuration combination, with particular attention to states, contexts and patterns. This review was not an independent manual verification of every clinical judgment. Completeness and clinical scores are therefore model-assisted assessments; there was no independent clinical adjudication or established inter-rater agreement.

\subsection{Models, experiments and accounting}\label{sec:experiments}

The extraction models are GPT-5.4 mini and Gemini 3.7 Flash, requested as \nolinkurl{gpt-5.4-mini-2026-03-17} and \nolinkurl{gemini-3.7-flash}, each with medium reasoning and JSON-object responses; maximum response allowances are 120,000 and 40,000 tokens, respectively. No temperature or random seed is specified. Settings are constant within each provider's comparisons but do not imply equal computation across providers or deterministic hosted inference.

Table~\ref{tab:design} lists the TAK comparisons. RQ1 compares the three architectures with both protocols, both models and four repetitions per combination (48 outputs). For RQ2, each addition is compared with the original two-run sequential reference, keeping the other settings unchanged; segmentation is tested on PET only, because AF fits a single discovery segment, and repair is paired with each exact parent. For RQ3, the combined configuration includes automatic preannotation, domain retrieval, 4,000-character concept discovery, semantic consolidation and guarded repair, chosen using the preceding results and the integration problems they exposed. It is compared with its own sequential reference, with four repetitions per protocol--model--configuration combination (32 outputs). The reference uses five requests per output; combined AF uses seven, because its source fits one discovery segment, and combined PET uses fourteen: eight discovery requests, four whole-source requests, consolidation and repair. Each discovery segment receives only attention entries anchored within that segment. The endpoint includes consolidation and repair, including empty or rejected proposals. The individual effects of the combined techniques are not identified by this package comparison.

EQ1 applies consolidation to the first A1 repetition of each protocol and model (four pairs). EQ2 revises four initial Asbru libraries (AF and PET, each with both models). Each library was produced by initial whole-document extraction followed by two calls to the same model: a source-only instruction inventory, generated by the model and not the evaluation reference, and revision of the original plans against that inventory. The libraries contained six and ten AF plans (Gemini and GPT) and eleven and 27 PET plans: 54 plans in total. The informed-authoring guidance was developed after examining these outputs, together with Asbru theory, the schema and expert examples. Each revision received that guidance, the source, the prior plans and automatic structural diagnostics, but no case-specific corrections, grading keys or clinical scores. Two technical interventions qualified the workflow: for AF/GPT, provider-enforced JSON-schema decoding was enabled during a retry after unusable output; for PET/Gemini, a script removed one extra brace from the earlier source-audit revision before it became the starting library, without changing its clinical content. There is no additional-revision control using the previous prompt, so the comparison tests a bundle of guidance, model revision, structural feedback and these interventions.

\begin{table}[tbp]
\centering\small
\caption{TAK experimental comparisons. All rows use both extraction models. The first three conditions have four repetitions per protocol and model; the remaining conditions have two. Calls are per output; all unlisted settings remain those of the sequential reference. The final matched comparison (RQ3) adds 32 outputs and is described in Section~\ref{sec:experiments}.}
\label{tab:design}
\begin{tabularx}{\textwidth}{@{}>{\raggedright\arraybackslash}p{0.25\textwidth}>{\raggedright\arraybackslash}Xcrr@{}}\toprule
Condition & Organization or changed setting & Protocols & Outputs & Calls\\\midrule
Direct (A0) & All ontological types in one request & AF, PET & 16 & 1\\
Independent (A1) & Six independent ontological-type requests & AF, PET & 16 & 6\\
Sequential reference & Concept inventory, three data-layer requests, then composites & AF, PET & 16 & 5\\
Compact examples & Adds the fixed worked-example pack & AF, PET & 8 & 5\\
Automatic preannotation & Adds a deterministic source attention map & AF, PET & 8 & 5\\
GPT-5.4 preannotation & Adds a source attention map prepared by GPT-5.4 & AF, PET & 8 & 5\\
Domain retrieval & Adds retrieved context at each stage & AF, PET & 8 & 5\\
4,000-character discovery & Eight concept-discovery segments; later stages use the whole source & PET & 4 & 12\\
8,000-character discovery & Four concept-discovery segments; later stages use the whole source & PET & 4 & 8\\\midrule
Reference + repair & Repairs each sequential-reference parent & AF, PET & 8 & $5+1$\\
Compact + repair & Repairs each compact-example parent & AF, PET & 8 & $5+1$\\\bottomrule
\end{tabularx}
\end{table}

In total, the TAK analyses concern 120 generated knowledge bases (48 architecture outputs, 32 outputs for the four whole-source additions, eight PET segmentation outputs and 32 final-comparison outputs) and 20 postprocessed derivatives (16 repairs and four consolidations). The original eight sequential-reference outputs serve as controls for the two-repetition addition experiments; eight further outputs extend the architecture comparison to four repetitions. Each output is scored before averaging repetitions, and combined summaries weight the four protocol--model blocks equally. Results are descriptive: repeated runs characterize variation on the studied documents but do not establish statistical superiority. API costs refer to the completed generation or revision steps in each comparison, using recorded provider usage and the prices applied to those runs. The preannotation comparison excludes the one-time GPT-5.4 map preparation. Attempts affected by response-formatting problems, interruptions or output-length or cost limits were recovered or repeated through technical corrections that did not change the authoring prompts or clinical information; failed technical attempts are excluded from the reported counts and costs, whereas defective candidates within completed outputs remain in the quality evaluation. Model-assisted assessment and human effort are outside the cost measure.

\section{Results}\label{sec:results}

Tables report completeness, structural correctness, clinical correctness and API cost per output. In the architecture table, bold type identifies the largest displayed mean for each quality measure within a protocol--model block; this emphasis describes observed means, not statistical significance. Detailed per-block results for the RQ2 and EQ1 comparisons are given in Supplementary \ref{app:tables}.

\subsection{RQ1: Extraction organization}\label{sec:res-rq1}

\begin{table}[tbp]
\centering\small\setlength{\tabcolsep}{3pt}
\caption{Extraction organization (RQ1). Quality values are mean percentages $\pm$ sample standard deviation over four repetitions; cost is the mean generation cost per output. All architectures use the whole source, common guidance and minimal examples. Direct, independent and sequential extraction use one, six and five requests, respectively.}
\label{tab:arch}
\begin{tabularx}{\textwidth}{>{\raggedright\arraybackslash}Xrrrr}
\toprule
Setting & Completeness (\%) & Structural (\%) & Clinical (\%) & Cost (US\$) \\
\midrule
\multicolumn{5}{l}{\textit{AF; GPT-5.4 mini}} \\
Direct (A0) & $89.9 \pm 2.5$ & $97.8 \pm 3.6$ & $91.2 \pm 2.1$ & 0.349 \\
Independent (A1) & $\mathbf{90.2 \pm 2.2}$ & $99.1 \pm 1.8$ & $89.7 \pm 3.6$ & 0.595 \\
Sequential reference & $89.4 \pm 1.1$ & $\mathbf{99.7 \pm 0.7}$ & $\mathbf{91.4 \pm 1.7}$ & 0.435 \\
\addlinespace
\multicolumn{5}{l}{\textit{AF; Gemini 3.7 Flash}} \\
Direct (A0) & $81.9 \pm 4.7$ & $98.6 \pm 2.0$ & $\mathbf{83.4 \pm 7.8}$ & 0.073 \\
Independent (A1) & $\mathbf{89.4 \pm 0.6}$ & $99.8 \pm 0.5$ & $82.4 \pm 4.0$ & 0.203 \\
Sequential reference & $87.4 \pm 3.0$ & $\mathbf{100.0 \pm 0.0}$ & $83.2 \pm 4.6$ & 0.193 \\
\addlinespace
\multicolumn{5}{l}{\textit{PET; GPT-5.4 mini}} \\
Direct (A0) & $78.2 \pm 1.2$ & $97.0 \pm 3.5$ & $89.4 \pm 3.4$ & 0.438 \\
Independent (A1) & $\mathbf{86.2 \pm 2.7}$ & $\mathbf{100.0 \pm 0.0}$ & $\mathbf{94.2 \pm 3.0}$ & 0.775 \\
Sequential reference & $81.4 \pm 3.6$ & $99.1 \pm 1.9$ & $93.7 \pm 1.4$ & 0.720 \\
\addlinespace
\multicolumn{5}{l}{\textit{PET; Gemini 3.7 Flash}} \\
Direct (A0) & $45.4 \pm 2.2$ & $94.4 \pm 11.1$ & $82.0 \pm 3.3$ & 0.068 \\
Independent (A1) & $\mathbf{76.1 \pm 3.9}$ & $\mathbf{96.5 \pm 5.4}$ & $\mathbf{85.2 \pm 3.0}$ & 0.269 \\
Sequential reference & $69.7 \pm 6.9$ & $95.9 \pm 5.8$ & $81.8 \pm 2.7$ & 0.242 \\
\bottomrule
\end{tabularx}
\end{table}

Across 16 outputs per architecture (Table~\ref{tab:arch}), mean completeness was 73.9\%, 85.5\% and 82.0\% for direct, independent and sequential extraction, respectively. The corresponding structural means were 96.9\%, 98.8\% and 98.7\%, and clinical means 86.5\%, 87.9\% and 87.5\%. Mean generation costs were US\$0.232, US\$0.460 and US\$0.397. Independent extraction had the highest mean completeness, 3.5 percentage points above sequential extraction; its structural and clinical advantages were smaller (0.2 and 0.3 points), at an additional US\$0.063 per output (15.9\%). Sequential extraction used fewer requests and cost less. These descriptive differences do not establish a universal architectural ranking.

On average, both ontological-type-oriented processes recovered more expected content than direct extraction. The gap came mostly from PET with Gemini (45.4\% for direct versus 76.1\% for independent extraction); for AF with GPT-5.4 mini, the three processes were within one point. Direct extraction nevertheless had the highest clinical correctness for AF with Gemini and the second highest for AF with GPT-5.4 mini. Because clinical correctness is calculated over the meanings actually returned, a method that returns a smaller set of relatively straightforward definitions can omit more knowledge yet retain a high clinical score; the experiment does not isolate this as a causal mechanism. Independent requests also included a larger proportion of dependency concepts, and export into globally unique namespaces left repeated or conflicting definitions unreconciled, so the A1 structural percentages do not establish that A1 produced a single semantically integrated knowledge base.

\subsection{RQ2: Additions to the sequential reference}\label{sec:res-rq2}

Table~\ref{tab:rq2} summarizes the mean change produced by each addition relative to the sequential reference.

\begin{table}[tbp]
\centering\small\setlength{\tabcolsep}{4pt}
\caption{Additions to the sequential reference (RQ2): mean change in percentage points relative to the original two-run sequential reference, with equal weight for each protocol--model block, and the ratio of generation cost to the reference cost. Repair is paired with its 16 exact parents; its cost is the additional request. Per-block values are in Supplementary Tables~\ref{tab:s-pre}--\ref{tab:s-repair}.}
\label{tab:rq2}
\begin{tabularx}{\textwidth}{>{\raggedright\arraybackslash}Xcrrrr}
\toprule
Addition & Blocks & $\Delta$Complete. & $\Delta$Structural & $\Delta$Clinical & Cost ratio \\
\midrule
Automatic preannotation & 4 & $+3.4$ & $+1.5$ & $+1.7$ & 2.17 \\
GPT-5.4 preannotation$^{a}$ & 4 & $-0.2$ & $+1.2$ & $+1.4$ & 1.26 \\
Compact worked examples & 4 & $+0.4$ & $+2.0$ & $-1.1$ & 1.02 \\
Domain retrieval & 4 & $+2.1$ & $+2.0$ & $+1.9$ & 0.97 \\
4,000-character discovery & 2 (PET) & $+17.0$ & $-41.5$ & $+3.1$ & 2.13 \\
8,000-character discovery & 2 (PET) & $+12.6$ & $-39.7$ & $+3.0$ & 1.71 \\
Guarded repair (16 pairs) & 4 & $0.0$ & $+1.0$ & $0.0$ & US\$0.08--0.12$^{b}$ \\
\bottomrule
\end{tabularx}
\par\smallskip\raggedright\footnotesize $^{a}$Excludes the one-time GPT-5.4 map preparation. $^{b}$Additional cost per repair request.
\end{table}

\paragraph{Preannotation (RQ2a)} Automatic preannotation changed mean completeness, structural correctness and clinical correctness by $+3.4$, $+1.5$ and $+1.7$ points, at 2.17 times the reference generation cost. GPT-5.4 preannotation changed them by $-0.2$, $+1.2$ and $+1.4$ points, at 1.26 times the cost. For PET, the automatic map contained 161 source attention entries and the GPT-5.4 map 11, despite instructions to seek complete coverage; for AF, the counts were 27 and 28. The automatic map aided discovery more on average but did not outperform the GPT-5.4 map in every block or measure, and the clinical decrease for PET/Gemini ($-3.2$ points, with $+5.9$ points of completeness) shows that additional cues can accompany less accurate authored meanings.

\paragraph{Worked examples and domain retrieval (RQ2b)} Compact examples changed the three measures by $+0.4$, $+2.0$ and $-1.1$ points at 1.02 times the reference cost. Retrieval changed them by $+2.1$, $+2.0$ and $+1.9$ points at 0.97 times the cost; it raised completeness in three of the four blocks, most for PET, while clinical correctness rose in two blocks and fell in two (one decrease was only 0.1 points). Both additions improved formal conformance on average, while the clinical effects remained mixed. One reading is that examples mainly teach the format and retrieved records mainly supply vocabulary and context, neither ensuring that a clinical rule is applied correctly; the study did not test these mechanisms separately.

\paragraph{Segmented concept discovery (RQ2c)} Shorter passages did find more of the expected PET content. The 4,000-character setting changed the three measures by $+17.0$, $-41.5$ and $+3.1$ points at 2.13 times the reference cost, and the 8,000-character setting by $+12.6$, $-39.7$ and $+3.0$ points at 1.71 times the cost. Broader discovery therefore came with a substantial integration problem: each passage can give rise to its own version of the same observation or state. Repeated names were accompanied by different fields, notes or operational settings; some variants were compatible, while others assigned incompatible types or definitions that impaired downstream references. The clinical assessment counted equivalent meanings once while retaining contradictory variants, which explains how more clinical content could be recovered while the dependency graph became less structurally usable.

\paragraph{Guarded repair (RQ2d)} Across 16 pairs, mean structural correctness rose from 98.8\% to 99.8\%, while completeness and clinical correctness remained 81.9\% and 86.7\%. Twelve parents already had full structural correctness, limiting the possible gain. The structural guard does not protect clinical meaning: one accepted PET repair replaced ordered comparisons on nominal dipstick categories with equality, removing formal errors but excluding higher categories allowed by the source. The affected units were already partial, so this additional defect did not change their scores; the unchanged clinical percentage therefore does not establish unchanged clinical meaning.

\subsection{RQ3: Final combined pipeline}\label{sec:res-rq3}

\begin{table}[tbp]
\centering\small\setlength{\tabcolsep}{3pt}
\caption{Final matched comparison (RQ3), four outputs per row. Values are mean percentages $\pm$ sample standard deviation; cost includes completed generation, consolidation and repair where applicable, excluding interrupted technical attempts. Both arms share the authoring guide and are assessed using the same reference knowledge and metric definitions. Bold marks the higher mean for each quality measure within a protocol--model block.}
\label{tab:final}
\begin{tabularx}{\textwidth}{>{\raggedright\arraybackslash}Xrrrr}
\toprule
Setting & Completeness (\%) & Structural (\%) & Clinical (\%) & Cost (US\$)\\
\midrule
\multicolumn{5}{l}{\textit{AF; GPT-5.4 mini}} \\
Sequential reference & $90.2 \pm 1.5$ & $99.4 \pm 0.7$ & $\mathbf{96.7 \pm 0.6}$ & 0.502 \\
Combined pipeline & $\mathbf{90.5 \pm 1.1}$ & $\mathbf{99.7 \pm 0.6}$ & $94.0 \pm 1.4$ & 0.741 \\
\addlinespace
\multicolumn{5}{l}{\textit{AF; Gemini 3.7 Flash}} \\
Sequential reference & $90.5 \pm 3.4$ & $98.8 \pm 1.7$ & $86.3 \pm 3.2$ & 0.204 \\
Combined pipeline & $\mathbf{92.2 \pm 1.4}$ & $\mathbf{100.0 \pm 0.0}$ & $\mathbf{88.0 \pm 3.8}$ & 0.490 \\
\addlinespace
\multicolumn{5}{l}{\textit{PET; GPT-5.4 mini}} \\
Sequential reference & $82.3 \pm 2.3$ & $\mathbf{100.0 \pm 0.0}$ & $94.4 \pm 1.7$ & 0.710 \\
Combined pipeline & $\mathbf{94.7 \pm 0.9}$ & $83.7 \pm 19.2$ & $\mathbf{96.5 \pm 0.9}$ & 2.665 \\
\addlinespace
\multicolumn{5}{l}{\textit{PET; Gemini 3.7 Flash}} \\
Sequential reference & $68.8 \pm 4.3$ & $\mathbf{97.6 \pm 4.8}$ & $81.3 \pm 4.1$ & 0.259 \\
Combined pipeline & $\mathbf{83.7 \pm 3.7}$ & $94.5 \pm 3.3$ & $\mathbf{90.2 \pm 2.0}$ & 1.687 \\
\bottomrule\end{tabularx}
\end{table}

For PET (Table~\ref{tab:final}), GPT-5.4 mini completeness changed from 82.3\% to 94.7\%, structural correctness from 100.0\% to 83.7\% and clinical correctness from 94.4\% to 96.5\%. Gemini 3.7 Flash completeness changed from 68.8\% to 83.7\%, structural correctness from 97.6\% to 94.5\% and clinical correctness from 81.3\% to 90.2\%. The combined PET/GPT structural result varied substantially between repetitions (sample standard deviation 19.2 points, compared with zero observed variation in its matched reference), so its high mean completeness should not be read as consistently successful structural integration. Fig.~\ref{fig:ui-validation} in the supplementary material shows one such output, in which 163 of 183 retained candidates were valid. For AF, GPT-5.4 mini completeness changed from 90.2\% to 90.5\%, structural correctness from 99.4\% to 99.7\% and clinical correctness from 96.7\% to 94.0\%; Gemini 3.7 Flash completeness changed from 90.5\% to 92.2\%, structural correctness from 98.8\% to 100.0\% and clinical correctness from 86.3\% to 88.0\%.

The short AF source already had high reference completeness and occupied a single discovery segment, leaving less room for the discovery gain observed on PET; additional retrieval and postprocessing could nevertheless change existing definitions, which is consistent with the AF/GPT clinical decrease. Mean included API cost rose from US\$0.419 to US\$1.396 per output, approximately 3.33 times the reference cost; the per-block ratios are approximately 1.48 for AF/GPT, 2.40 for AF/Gemini, 3.75 for PET/GPT and 6.51 for PET/Gemini.

Consolidation reduced the combined-arm inventory from 2,439 to 2,004 candidates. It also removed unique source details and occasionally redirected references to clinically different concepts: in one PET output, a coagulopathy dependency was merged into pulmonary edema, corrupting an anesthesia condition; in another, conflicting merge groups left the inventory and its duplicate-name and dependency errors unchanged. An accepted AF repair corrected a type error but made an at-least-two eligibility rule require exactly two criteria. Across these outputs, repair increased valid candidates from 1,821 to 1,829 of 2,004; unresolved identity collisions remained outside its bounded field-edit scope. A smaller inventory or a higher structural percentage therefore does not establish clinically lossless integration.

For the 16 combined-pipeline outputs, the Mediator's XML reader, which turns each TAK file into the objects used for temporal reasoning, loaded 1,980 of the 2,002 emitted files. The 22 files that did not load all specify a maximum gap between groups in periodic patterns. Loading shows only that the reader can deserialize each file; it says nothing about whether the knowledge base would derive correct abstractions from patient data.

\subsection{EQ1: Exploratory semantic consolidation}\label{sec:res-eq1}

Applying all 77 proposed merge groups to the first A1 repetition in each protocol--model block reduced 528 entities to 429 (18.8\%); 35 groups included differently named definitions (Supplementary Table~\ref{tab:s-cons}). Completeness and clinical correctness were unchanged in all four pairs, and no surviving entity became structurally invalid. PET/Gemini retained its 15 invalid entities while losing 18 valid duplicates, so its structural ratio changed from 115/130 to 97/112; the lower percentage reflects the smaller inventory rather than newly broken rules. The consolidation request added US\$0.113 per output on average (from US\$0.474 to US\$0.587); the corresponding sequential outputs averaged US\$0.369. Unchanged scores did not mean unchanged content: in one merge, the thyroid-stimulating hormone (TSH) concept, on which other definitions depend, gained a measurement unit that the source does not state; the score did not change because the TSH item was already rated partially correct. Other merges kept narrower ranges of allowed values or different measurement scales.

\subsection{EQ2: Exploratory Asbru revision}\label{sec:eq2}

\begin{table}[tbp]
\centering\small
\caption{Exploratory Asbru informed-authoring revision (EQ2), one paired revision per model and protocol. Cells give before $\rightarrow$ after counts and percentages. Structural correctness follows the same input plans; completeness and clinical correctness use their respective semantic units. Percentages are per library.}
\label{tab:asbru}
\setlength{\tabcolsep}{6pt}\renewcommand{\arraystretch}{1.15}
\begin{tabular}{@{}llccc@{}}\toprule
Protocol & Model & Completeness & Structural correctness & Clinical correctness\\\midrule
AF & Gemini 3.7 Flash & \shortstack{$32/33\rightarrow32/33$\\\footnotesize 97.0\%$\rightarrow$97.0\%} & \shortstack{$0/6\rightarrow6/6$\\\footnotesize 0.0\%$\rightarrow$100.0\%} & \shortstack{$29/33\rightarrow29/33$\\\footnotesize 87.9\%$\rightarrow$87.9\%}\\\addlinespace
AF & GPT-5.4 mini & \shortstack{$33/33\rightarrow33/33$\\\footnotesize 100.0\%$\rightarrow$100.0\%} & \shortstack{$1/10\rightarrow10/10$\\\footnotesize 10.0\%$\rightarrow$100.0\%} & \shortstack{$29/35\rightarrow29/35$\\\footnotesize 82.9\%$\rightarrow$82.9\%}\\\addlinespace
PET & Gemini 3.7 Flash & \shortstack{$28/43\rightarrow28/43$\\\footnotesize 65.1\%$\rightarrow$65.1\%} & \shortstack{$2/11\rightarrow11/11$\\\footnotesize 18.2\%$\rightarrow$100.0\%} & \shortstack{$18/28\rightarrow17/28$\\\footnotesize 64.3\%$\rightarrow$60.7\%}\\\addlinespace
PET & GPT-5.4 mini & \shortstack{$32/43\rightarrow32/43$\\\footnotesize 74.4\%$\rightarrow$74.4\%} & \shortstack{$9/27\rightarrow19/27$\\\footnotesize 33.3\%$\rightarrow$70.4\%} & \shortstack{$31/32\rightarrow30/32$\\\footnotesize 96.9\%$\rightarrow$93.8\%}\\\midrule
Pooled & Both models & -- & \shortstack{$12/54\rightarrow46/54$\\\footnotesize 22.2\%$\rightarrow$85.2\%} & --\\\bottomrule
\end{tabular}
\end{table}

Structural correctness of the 54 input plans increased from 12/54 (22.2\%) to 46/54 (85.2\%) (Table~\ref{tab:asbru}). Both AF libraries and the Gemini PET library met the structural requirements for all retained input plans; the GPT-5.4 mini PET library retained unresolved temporal or clinical steps and a dependent parent failure. Two added authored components and five automatically generated helper plans were also valid but do not increase the paired numerator. Completeness was unchanged, as were the AF clinical scores, although Gemini introduced an unsupported oral-route detail and valid medication wrappers still lacked explicit option-selection guards. Each PET output lost one fully faithful unit under the conservative assessment of stabilization before delivery: one revised library could make progression wait until a continuing treatment had finished, and the other allowed progression as soon as the treatment started; neither clearly encoded the required clinical stabilization. Gemini PET also retained timing ambiguities affecting five clinical units, because fixed weekly cycles did not unambiguously preserve the textual timing exceptions. The additional authoring step cost US\$0.95 for the four libraries, excluding preparation and failed technical attempts. Additional guidance and revision thus made more plans formally acceptable while preserving, or introducing, ambiguities in when actions may proceed.

\section{Discussion}\label{sec:discussion}

\subsection{Principal findings}

Both ontological-type-oriented processes recovered more expected knowledge on average than direct extraction. Independent requests had the highest mean completeness, while sequential requests cost less. Shared definitions may aid consistency but can also carry omissions into later stages; because request count and grouping differ, the comparison supports an implementation choice rather than a causal explanation based solely on dependency passing. The references against which completeness is measured largely build on knowledge bases authored by two experienced knowledge engineers; recovering most of this knowledge from the guideline text is therefore a substantive result, although it rests on two protocols.

Independent extraction also creates an integration task. Consolidation reduced the inventory while preserving completeness and clinical-correctness scores in the four pilot outputs, but some merges changed units, domains or measurement scales. Independent extraction followed by semantic consolidation is therefore a promising configuration for further research, while sequential extraction remains the evaluated lower-cost comparator. The final sequential combination recovered substantially more expected PET content, with smaller AF changes, at higher cost and with remaining integration defects. It is a candidate draft-acquisition option when broader recovery justifies the additional cost and review, not an automatic replacement for the simpler reference.

Several results run against simple expectations, and they are easier to interpret when completeness and correctness are read separately. In three of the four protocol--model blocks, direct extraction's clinical correctness was at least as high as that of one or both ontological-type-oriented processes, although it recovered the least content. Automatic preannotation raised PET/Gemini completeness while lowering its clinical correctness, consistent with additional cues drawing out content that the model then represented less accurately. In the final comparison, AF/GPT-5.4 mini lost 2.7 points of clinical correctness while its completeness barely changed: with little missing content to recover, postprocessing may mainly have altered definitions that were already correct, as the accepted at-least-two to exactly-two repair illustrates. Segmentation raised PET completeness by 11 to 19 points but reduced structural correctness to between 51\% and 58\%; integrating the definitions, rather than finding them, became the bottleneck, and the final configuration therefore paired segmentation with consolidation and repair. These explanations are consistent with the observed errors but were not isolated experimentally.

The limited gains from other additions are compatible with their roles. Attention maps can improve discovery without resolving difficult temporal logic; examples can improve formal structure without preserving every qualifier; guarded repair protects structural properties rather than clinical meaning. Retrieval results are consistent with useful additional context in some settings but do not establish a uniform clinical benefit. Implicit knowledge deserves particular attention: in an expert specification of a guideline, only about half of the elements could be traced to its text \cite{hatsek2010}. Here the model could supply such knowledge, and the reference completes implicit values with standard clinical definitions, so the results concern acquisition with clinical completion, not literal extraction alone.

In the Asbru extension, the additional revision resolved many structural omissions, but some new policies introduced clinical ambiguity about when actions may proceed. The separation between structural and clinical results is the central finding of that extension. Across both tasks, the repair and consolidation analyses identify clinically harmful changes that an unchanged aggregate score can hide; a smaller inventory, valid XML and high completeness should not be treated as interchangeable evidence of acquisition quality.

\subsection{Relation to previous work}

The work extends temporal-knowledge authoring from entering elicited definitions toward acquiring them from text \cite{shahar1999}, while retaining the ontology-aware interpretation required in gradual formalization \cite{shahar2004,shalom2008}. Like Text2MDT, NICE-guideline conversion and Guideline2Graph \cite{zhu2024,guptaNICE2026,kilic2026}, it treats decomposition and intermediate representations as design choices, but it targets an interconnected temporal-abstraction knowledge base with formal dependencies. Those studies use different representations and assessment units, such as decision-tree recovery or accuracy on patient cases, so their scores do not support a direct numerical ranking against TAK acquisition. The potential practical value of the approach is to support knowledge engineers in preparing and reviewing formal clinical knowledge; reduced human workload and improved patient outcomes were not measured and remain prospective benefits.

\subsection{Limitations}

Evaluation is limited to two protocol documents. They were not used in the initial development of the TAK prompts and baseline, but their experimental results informed the final configuration and their procedural outputs informed the Asbru guidance; additional independent protocols are needed to assess transfer across specialties and institutions. Four repetitions per architecture and final-comparison condition provide a descriptive view of run-to-run variation; other comparisons retain two repetitions, and the exploratory pilots have one output per protocol--model block. The final comparison tests the additions as a package and does not identify their separate contributions or an optimal combination.

Completeness and clinical correctness used reference-based matching and GPT-5.6 Sol, with review of the intermediate TAK tables by the first author; there was no independent clinical adjudication or established inter-rater agreement. Output structure could reveal masked conditions, and reference knowledge or model-assisted judgments could contain errors. The assessor and one of the two extraction models come from the same model family, and model judges can favor outputs that resemble their own \cite{panickssery2024}. Equal reference-item weights ignore differences in clinical consequence, the structural percentage depends on the mix of candidates in each output, and a unit already rated partial can acquire another defect without changing the aggregate score.

Clinical completions were allowed in all TAK conditions, so the task is broader than literal extraction. Completed fields are not marked, no source-fidelity-only score or record-level retrieval analysis is reported, and how much of each output came from the text rather than from the model is not measured. The models may also have encountered the widely available 2002 ACOG guideline during training, whereas the AF protocol is an unpublished local document; because hosted models' training data cannot be inspected, the results do not separate knowledge read from the protocol from knowledge the models already contained \cite{sainz2023}. Excluded technical attempts limit claims about end-to-end reliability and expenditure, and hosted models can change between runs. Finally, schema conformance and individual Mediator loading do not demonstrate patient-level inference; boundary values, missing observations, overlapping contexts and temporal separation require discriminating patient traces. Asbru additionally needs executable predicates, verified selection and completion behavior, and links to TAK definitions.

\subsection{Future work}

The next study should compare the complete independent-plus-consolidation pipeline, compare additions under the same final consolidation step, and evaluate additional unseen protocols with qualified independent reviewers. A matched architecture study with equal request grouping and allowances would better isolate information sharing, and a matched comparison with a stronger extraction model could provide an additional reference point. Where item-level records permit, an analysis on a common reference-item denominator could measure expected items that are both clinically correct and structurally usable with their dependencies. Saving the retrieved context and marking which fields the model completed would make future acquisition studies easier to inspect. Patient traces and timed correction work are needed to establish operational reliability and practical savings, and Asbru requires fuller temporal and execution semantics before such evaluations can extend to procedural plans.

\section{Conclusions}\label{sec:conclusions}

We developed and evaluated a process for acquiring formal temporal-abstraction knowledge, and, in an exploratory extension, procedural plan knowledge, from free-text clinical protocols. It combines model-based authoring, dependency-aware construction and separate assessment of completeness, structural correctness and clinical correctness. Independent ontological-type extraction recovered more expected knowledge on average, while sequential extraction cost less. The selected combined pipeline improved PET recovery at higher API cost and with remaining integration defects, and consolidation and repair could change clinical meaning without changing an aggregate score. The exploratory Asbru revision improved structural conformance without increasing completeness or resolving all clinical control-flow problems. Across both tasks, the findings support inspectable draft acquisition rather than automatic clinical deployment: recovering knowledge, representing it validly and preserving its clinical meaning are distinct requirements that must be evaluated separately.

\section*{CRediT authorship contribution statement}

\textbf{Nevo Levi:} Conceptualization, Methodology, Software, Investigation, Formal analysis, Data curation, Visualization, Writing -- original draft. \textbf{Yuval Shahar:} Conceptualization, Methodology, Supervision, Funding acquisition, Writing -- review \& editing.

\section*{Declaration of competing interest}

The authors declare that they have no known competing financial interests or personal relationships that could have appeared to influence the work reported in this paper.

\section*{Funding}

This research was supported by a research grant from the National Committee for Health Research (No. 2020/284), an Israel Precision Medicine Partnership (IPMP) grant (No. 3543/21), and the European Union's research and innovation programme under grant agreement No. 101156210 (CARAMEL).

\section*{Acknowledgements}

We thank Dr. Erez Shalom for the TAK and Asbru schemas and expert plans on which this work builds, and Bruria Ben Shahar for sharing clinical protocols and her TAK knowledge-engineering materials. We also thank the members of the research group, whose earlier work, including the Mediator software, this study builds on; Herzfeld Geriatric Medical Center, whose protocols reached us through its collaboration with the group; and the CARAMEL consortium for the prevention programme used during development. This article is based on the first author's M.Sc. thesis at Ben-Gurion University of the Negev.

\section*{Data availability}

The evaluation sources are an unpublished local hospital protocol and a copyrighted guideline, and cannot be redistributed by the authors. The prompts, intermediate outputs and assessment records are available from the corresponding author on reasonable request.

\section*{Declaration of generative AI and AI-assisted technologies in the manuscript preparation process}

Claude (Anthropic) assisted with language editing and shortening the manuscript. The first author reviewed the edits, and the authors take full responsibility for the final text.

\bibliographystyle{elsarticle-num}
\bibliography{references}

\begin{thebibliography}{10}
\expandafter\ifx\csname url\endcsname\relax
  \def\url#1{\texttt{#1}}\fi
\expandafter\ifx\csname urlprefix\endcsname\relax\def\urlprefix{URL }\fi
\expandafter\ifx\csname href\endcsname\relax
  \def\href#1#2{#2} \def\path#1{#1}\fi

\bibitem{peleg2013}
M.~Peleg, Computer-interpretable clinical guidelines: A methodological review,
  Journal of Biomedical Informatics 46~(4) (2013) 744--763.
\newblock \href {https://doi.org/10.1016/j.jbi.2013.06.009}
  {\path{doi:10.1016/j.jbi.2013.06.009}}.

\bibitem{shalom2015}
E.~Shalom, Y.~Shahar, Y.~Parmet, E.~Lunenfeld, A multiple-scenario assessment
  of the effect of a continuous-care, guideline-based decision support system
  on clinicians' compliance to clinical guidelines, International Journal of
  Medical Informatics 84~(4) (2015) 248--262.
\newblock \href {https://doi.org/10.1016/j.ijmedinf.2015.01.004}
  {\path{doi:10.1016/j.ijmedinf.2015.01.004}}.

\bibitem{shalom2016}
E.~Shalom, Y.~Shahar, E.~Lunenfeld, An architecture for a continuous,
  user-driven, and data-driven application of clinical guidelines and its
  evaluation, Journal of Biomedical Informatics 59 (2016) 130--148.
\newblock \href {https://doi.org/10.1016/j.jbi.2015.11.006}
  {\path{doi:10.1016/j.jbi.2015.11.006}}.

\bibitem{benShahar2026}
B.~Ben~Shahar, Y.~Shahar, S.~Jaffe, O.~Cohen, E.~Shalom, M.~Selivanova,
  E.~Rimon, I.~Hochberg, A.~Goldstein, Integrating retrospective quality
  assessment with real-time guideline application to support the episodic
  application of clinical guidelines over significant time periods, Journal of
  Biomedical Informatics 173 (2026) 104975.
\newblock \href {https://doi.org/10.1016/j.jbi.2025.104975}
  {\path{doi:10.1016/j.jbi.2025.104975}}.

\bibitem{latoszek2010}
A.~Latoszek-Berendsen, H.~Tange, H.~J. van~den Herik, A.~Hasman, From clinical
  practice guidelines to computer-interpretable guidelines: A literature
  overview, Methods of Information in Medicine 49~(6) (2010) 550--570.
\newblock \href {https://doi.org/10.3414/ME10-01-0056}
  {\path{doi:10.3414/ME10-01-0056}}.

\bibitem{shahar1997}
Y.~Shahar, A framework for knowledge-based temporal abstraction, Artificial
  Intelligence 90~(1--2) (1997) 79--133.
\newblock \href {https://doi.org/10.1016/S0004-3702(96)00025-2}
  {\path{doi:10.1016/S0004-3702(96)00025-2}}.

\bibitem{boaz2005}
D.~Boaz, Y.~Shahar, A framework for distributed mediation of
  temporal-abstraction queries to clinical databases, Artificial Intelligence
  in Medicine 34~(1) (2005) 3--24.
\newblock \href {https://doi.org/10.1016/j.artmed.2004.07.009}
  {\path{doi:10.1016/j.artmed.2004.07.009}}.

\bibitem{miksch1997}
S.~Miksch, Y.~Shahar, P.~Johnson, Asbru: A task-specific, intention-based, and
  time-oriented language for representing skeletal plans, in: E.~Motta, F.~van
  Harmelen, C.~Pierret-Golbreich, I.~Filby, N.~Wijngaards (Eds.), Proceedings
  of the 7th Workshop on Knowledge Engineering: Methods \& Languages
  ({KEML-97}), Milton Keynes, UK, 1997.

\bibitem{shahar1998}
Y.~Shahar, S.~Miksch, P.~Johnson, The {Asgaard} project: A task-specific
  framework for the application and critiquing of time-oriented clinical
  guidelines, Artificial Intelligence in Medicine 14~(1--2) (1998) 29--51.
\newblock \href {https://doi.org/10.1016/S0933-3657(98)00015-3}
  {\path{doi:10.1016/S0933-3657(98)00015-3}}.

\bibitem{acog2002}
{American College of Obstetricians and Gynecologists}, {ACOG Practice Bulletin
  No. 33}: Diagnosis and management of preeclampsia and eclampsia, Obstetrics
  \& Gynecology 99~(1) (2002) 159--167, study evaluation source; see
  Supplementary Appendix A.
\newblock \href {https://doi.org/10.1016/S0029-7844(01)01747-1}
  {\path{doi:10.1016/S0029-7844(01)01747-1}}.

\bibitem{shahar1999}
Y.~Shahar, H.~Chen, D.~P. Stites, L.~V. Basso, H.~Kaizer, D.~M. Wilson, M.~A.
  Musen, Semi-automated entry of clinical temporal-abstraction knowledge,
  Journal of the American Medical Informatics Association 6~(6) (1999)
  494--511.
\newblock \href {https://doi.org/10.1136/jamia.1999.0060494}
  {\path{doi:10.1136/jamia.1999.0060494}}.

\bibitem{shahar2004}
Y.~Shahar, O.~Young, E.~Shalom, M.~Galperin, A.~Mayaffit, R.~Moskovitch,
  A.~Hessing, A framework for a distributed, hybrid, multiple-ontology
  clinical-guideline library, and automated guideline-support tools, Journal of
  Biomedical Informatics 37~(5) (2004) 325--344.
\newblock \href {https://doi.org/10.1016/j.jbi.2004.07.001}
  {\path{doi:10.1016/j.jbi.2004.07.001}}.

\bibitem{hatsek2010}
A.~Hatsek, Y.~Shahar, M.~Taieb-Maimon, E.~Shalom, D.~Klimov, E.~Lunenfeld, A
  scalable architecture for incremental specification and maintenance of
  procedural and declarative clinical decision-support knowledge, The Open
  Medical Informatics Journal 4~(1) (2010) 255--277.
\newblock \href {https://doi.org/10.2174/1874431101004010255}
  {\path{doi:10.2174/1874431101004010255}}.

\bibitem{zhu2024}
W.~Zhu, W.~Li, X.~Tian, P.~Wang, X.~Wang, J.~Chen, Y.~Wu, Y.~Ni, G.~Xie,
  \href{https://arxiv.org/abs/2401.02034}{{Text2MDT}: Extracting medical
  decision trees from medical texts}, arXiv preprint arXiv:2401.02034 (2024).
\newline\urlprefix\url{https://arxiv.org/abs/2401.02034}

\bibitem{guptaNICE2026}
A.~Gupta, D.~Prociuk, A.~Russo, B.~C. Delaney, Automatic conversion of {NICE}
  guidelines to an executable computational model using large language models,
  Learning Health Systems 10~(4) (2026) e70114.
\newblock \href {https://doi.org/10.1002/lrh2.70114}
  {\path{doi:10.1002/lrh2.70114}}.

\bibitem{kilic2026}
O.~S. Kilic, Y.~Z. Gurbuz, C.~O. Yaldiz, A.~Nawar, E.~Haxholli, O.~Can,
  E.~Waxman,
  \href{https://openaccess.thecvf.com/content/CVPR2026W/Med-Reasoner/html/Kilic_Guideline2Graph_Profile-Aware_Multimodal_Parsing_for_Executable_Clinical_Decision_Graphs_CVPRW_2026_paper.html}{{Guideline2Graph}:
  Profile-aware multimodal parsing for executable clinical decision graphs},
  in: Proceedings of the IEEE/CVF Conference on Computer Vision and Pattern
  Recognition (CVPR) Workshops, 2026, pp. 6942--6951.
\newline\urlprefix\url{https://openaccess.thecvf.com/content/CVPR2026W/Med-Reasoner/html/Kilic_Guideline2Graph_Profile-Aware_Multimodal_Parsing_for_Executable_Clinical_Decision_Graphs_CVPRW_2026_paper.html}

\bibitem{peleg2003}
M.~Peleg, S.~Tu, J.~Bury, P.~Ciccarese, J.~Fox, R.~A. Greenes, R.~Hall, P.~D.
  Johnson, N.~Jones, A.~Kumar, S.~Miksch, S.~Quaglini, A.~Seyfang, E.~H.
  Shortliffe, M.~Stefanelli, Comparing computer-interpretable guideline models:
  A case-study approach, Journal of the American Medical Informatics
  Association 10~(1) (2003) 52--68.
\newblock \href {https://doi.org/10.1197/jamia.M1135}
  {\path{doi:10.1197/jamia.M1135}}.

\bibitem{shalom2008}
E.~Shalom, Y.~Shahar, M.~Taieb-Maimon, G.~Bar, A.~Yarkoni, O.~Young, S.~B.
  Martins, L.~Vaszar, M.~K. Goldstein, Y.~Liel, A.~Leibowitz, T.~Marom,
  E.~Lunenfeld, A quantitative assessment of a methodology for collaborative
  specification and evaluation of clinical guidelines, Journal of Biomedical
  Informatics 41~(6) (2008) 889--903.
\newblock \href {https://doi.org/10.1016/j.jbi.2008.04.009}
  {\path{doi:10.1016/j.jbi.2008.04.009}}.

\bibitem{shahar1996}
Y.~Shahar, M.~A. Musen, Knowledge-based temporal abstraction in clinical
  domains, Artificial Intelligence in Medicine 8~(3) (1996) 267--298.
\newblock \href {https://doi.org/10.1016/0933-3657(95)00036-4}
  {\path{doi:10.1016/0933-3657(95)00036-4}}.

\bibitem{peleg2017}
M.~Peleg, Y.~Shahar, S.~Quaglini, A.~Fux, G.~Garc{\'i}a-S{\'a}ez, A.~Goldstein,
  M.~E. Hernando, D.~Klimov, I.~Mart{\'i}nez-Sarriegui, C.~Napolitano,
  E.~Parimbelli, M.~Rigla, L.~Sacchi, E.~Shalom, P.~Soffer, {MobiGuide}: A
  personalized and patient-centric decision-support system and its evaluation
  in the atrial fibrillation and gestational diabetes domains, User Modeling
  and User-Adapted Interaction 27~(2) (2017) 159--213.
\newblock \href {https://doi.org/10.1007/s11257-017-9190-5}
  {\path{doi:10.1007/s11257-017-9190-5}}.

\bibitem{hl7cpg2024}
{HL7 International}, \href{https://hl7.org/fhir/uv/cpg/}{{Clinical Practice
  Guidelines Implementation Guide}, version 2.0.0 ({STU2})}, accessed 14
  October 2026 (2024).
\newline\urlprefix\url{https://hl7.org/fhir/uv/cpg/}

\bibitem{hl7plan2023}
{HL7 International},
  \href{https://hl7.org/fhir/R5/plandefinition.html}{{PlanDefinition}: {FHIR}
  {Release} 5}, accessed 14 October 2026 (2023).
\newline\urlprefix\url{https://hl7.org/fhir/R5/plandefinition.html}

\bibitem{hl7cql2026}
{HL7 International}, \href{https://cql.hl7.org/}{{Clinical Quality Language
  Specification}, version 2.0.0 ({Release} 2, {STU1})}, accessed 14 October
  2026 (2026).
\newline\urlprefix\url{https://cql.hl7.org/}

\bibitem{whoSMART}
{World Health Organization},
  \href{https://www.who.int/teams/digital-health-and-innovation/smart-guidelines}{{SMART
  Guidelines}}, accessed 14 October 2026 (n.d.).
\newline\urlprefix\url{https://www.who.int/teams/digital-health-and-innovation/smart-guidelines}

\bibitem{whoDAK2022}
{World Health Organization},
  \href{https://www.who.int/publications/m/item/who-digital-accelerator-kits}{{SMART
  Guidelines}: {Digital Adaptation Kits}: Implementation research and technical
  support}, accessed 14 October 2026 (2022).
\newline\urlprefix\url{https://www.who.int/publications/m/item/who-digital-accelerator-kits}

\bibitem{kaiser2007}
K.~Kaiser, C.~Akkaya, S.~Miksch, How can information extraction ease
  formalizing treatment processes in clinical practice guidelines? {A} method
  and its evaluation, Artificial Intelligence in Medicine 39~(2) (2007)
  151--163.
\newblock \href {https://doi.org/10.1016/j.artmed.2006.07.011}
  {\path{doi:10.1016/j.artmed.2006.07.011}}.

\bibitem{kaiser2009}
K.~Kaiser, S.~Miksch, Versioning computer-interpretable guidelines:
  Semi-automatic modeling of `living guidelines' using an information
  extraction method, Artificial Intelligence in Medicine 46~(1) (2009) 55--66.
\newblock \href {https://doi.org/10.1016/j.artmed.2008.08.009}
  {\path{doi:10.1016/j.artmed.2008.08.009}}.

\bibitem{agrawal2022}
M.~Agrawal, S.~Hegselmann, H.~Lang, Y.~Kim, D.~Sontag, Large language models
  are few-shot clinical information extractors, in: Proceedings of the 2022
  Conference on Empirical Methods in Natural Language Processing, 2022, pp.
  1998--2022.
\newblock \href {https://doi.org/10.18653/v1/2022.emnlp-main.130}
  {\path{doi:10.18653/v1/2022.emnlp-main.130}}.

\bibitem{brown2020}
T.~B. Brown, B.~Mann, N.~Ryder, M.~Subbiah, J.~D. Kaplan, P.~Dhariwal,
  A.~Neelakantan, P.~Shyam, G.~Sastry, A.~Askell, S.~Agarwal, A.~Herbert-Voss,
  G.~Krueger, T.~Henighan, R.~Child, A.~Ramesh, D.~Ziegler, J.~Wu, C.~Winter,
  C.~Hesse, M.~Chen, E.~Sigler, M.~Litwin, S.~Gray, B.~Chess, J.~Clark,
  C.~Berner, S.~McCandlish, A.~Radford, I.~Sutskever, D.~Amodei,
  \href{https://proceedings.neurips.cc/paper/2020/hash/1457c0d6bfcb4967418bfb8ac142f64a-Abstract.html}{Language
  models are few-shot learners}, in: Advances in Neural Information Processing
  Systems, Vol.~33, 2020, pp. 1877--1901.
\newline\urlprefix\url{https://proceedings.neurips.cc/paper/2020/hash/1457c0d6bfcb4967418bfb8ac142f64a-Abstract.html}

\bibitem{he2024}
Y.~He, B.~Tang, X.~Wang, Generative models for automatic medical decision rule
  extraction from text, in: Proceedings of the 2024 Conference on Empirical
  Methods in Natural Language Processing, 2024, pp. 7034--7048.
\newblock \href {https://doi.org/10.18653/v1/2024.emnlp-main.399}
  {\path{doi:10.18653/v1/2024.emnlp-main.399}}.

\bibitem{hou2025}
R.~Hou, X.~Wang, W.~Zhang, Z.~Song, K.~Wang, Y.~Chen, J.~Liu, T.~Ruan, Decision
  tree extraction for clinical decision support system with if-else pseudocode
  and {PlanSelect} strategy, IEEE Journal of Biomedical and Health Informatics
  29~(5) (2025) 3642--3653.
\newblock \href {https://doi.org/10.1109/JBHI.2025.3529682}
  {\path{doi:10.1109/JBHI.2025.3529682}}.

\bibitem{deng2026}
R.~Deng, G.~Martin, T.~Wang, G.~Zhang, Y.~Liu, C.~Weng, Y.~Wang, J.~F.
  Rousseau, Y.~Peng, {CPGPrompt}: Translating clinical guidelines into large
  language model-executable decision support, Journal of the American Medical
  Informatics Association 33~(4) (2026) 855--862.
\newblock \href {https://doi.org/10.1093/jamia/ocag026}
  {\path{doi:10.1093/jamia/ocag026}}.

\bibitem{adrouji2025}
S.~Adrouji, A.~Mouazer, J.-B. Lamy, From guidelines to code: Formalizing
  {STOPP/START} criteria using {LLM}s and {RAG} for clinical decision support,
  Studies in Health Technology and Informatics 332 (2025) 42--46.
\newblock \href {https://doi.org/10.3233/SHTI251492}
  {\path{doi:10.3233/SHTI251492}}.

\bibitem{blouin2026}
R.~Blouin, K.~Sedki, J.-B. Lamy, {LLM}-based extraction of clinical practice
  guidelines into structured arguments, Studies in Health Technology and
  Informatics 338 (2026) 31--35.
\newblock \href {https://doi.org/10.3233/SHTI260790}
  {\path{doi:10.3233/SHTI260790}}.

\bibitem{kourani2024}
H.~Kourani, A.~Berti, D.~Schuster, W.~M.~P. van~der Aalst, Evaluating large
  language models on business process modeling: Framework, benchmark, and
  self-improvement analysis, Software and Systems Modeling 25~(4) (2026)
  1151--1186.
\newblock \href {https://doi.org/10.1007/s10270-025-01318-w}
  {\path{doi:10.1007/s10270-025-01318-w}}.

\bibitem{ji2023}
Z.~Ji, N.~Lee, R.~Frieske, T.~Yu, D.~Su, Y.~Xu, E.~Ishii, Y.~Bang, A.~Madotto,
  P.~Fung, Survey of hallucination in natural language generation, ACM
  Computing Surveys 55~(12) (2023) 1--38.
\newblock \href {https://doi.org/10.1145/3571730} {\path{doi:10.1145/3571730}}.

\bibitem{liu2024}
N.~F. Liu, K.~Lin, J.~Hewitt, A.~Paranjape, M.~Bevilacqua, F.~Petroni,
  P.~Liang, Lost in the middle: How language models use long contexts,
  Transactions of the Association for Computational Linguistics 12 (2024)
  157--173.
\newblock \href {https://doi.org/10.1162/tacl_a_00638}
  {\path{doi:10.1162/tacl_a_00638}}.

\bibitem{hsu2025}
H.-Y. Hsu, L.-W. Chen, W.-T. Hsu, Y.-W. Hsieh, S.-S. Chang, Extracting clinical
  guideline information using two large language models: Evaluation study,
  Journal of Medical Internet Research 27 (2025) e73486.
\newblock \href {https://doi.org/10.2196/73486} {\path{doi:10.2196/73486}}.

\bibitem{zheng2023}
L.~Zheng, W.-L. Chiang, Y.~Sheng, S.~Zhuang, Z.~Wu, Y.~Zhuang, Z.~Lin, Z.~Li,
  D.~Li, E.~P. Xing, H.~Zhang, J.~E. Gonzalez, I.~Stoica, Judging
  {LLM}-as-a-judge with {MT-Bench} and {Chatbot Arena}, in: Advances in Neural
  Information Processing Systems, Vol.~36, 2023, pp. 46595--46623.
\newblock \href {https://doi.org/10.52202/075280-2020}
  {\path{doi:10.52202/075280-2020}}.

\bibitem{panickssery2024}
A.~Panickssery, S.~R. Bowman, S.~Feng, {LLM} evaluators recognize and favor
  their own generations, in: Advances in Neural Information Processing Systems,
  Vol.~37, 2024, pp. 68772--68802.
\newblock \href {https://doi.org/10.52202/079017-2197}
  {\path{doi:10.52202/079017-2197}}.

\bibitem{lewis2020}
P.~Lewis, E.~Perez, A.~Piktus, F.~Petroni, V.~Karpukhin, N.~Goyal,
  H.~K{\"u}ttler, M.~Lewis, W.-t. Yih, T.~Rockt{\"a}schel, S.~Riedel, D.~Kiela,
  \href{https://proceedings.neurips.cc/paper/2020/hash/6b493230205f780e1bc26945df7481e5-Abstract.html}{Retrieval-augmented
  generation for knowledge-intensive {NLP} tasks}, in: Advances in Neural
  Information Processing Systems, Vol.~33, 2020, pp. 9459--9474.
\newline\urlprefix\url{https://proceedings.neurips.cc/paper/2020/hash/6b493230205f780e1bc26945df7481e5-Abstract.html}

\bibitem{khodambashi2015}
S.~Khodambashi, L.~Slaughter, {\O}.~Nytr{\o}, Computer-interpretable clinical
  guidelines: A review and analysis of evaluation criteria for authoring
  methods, Studies in Health Technology and Informatics 216 (2015) 954.
\newblock \href {https://doi.org/10.3233/978-1-61499-564-7-954}
  {\path{doi:10.3233/978-1-61499-564-7-954}}.

\bibitem{gallifant2025}
J.~Gallifant, M.~Afshar, S.~Ameen, Y.~Aphinyanaphongs, S.~Chen, G.~Cacciamani,
  D.~Demner-Fushman, D.~Dligach, R.~Daneshjou, C.~Fernandes, L.~H. Hansen,
  A.~Landman, L.~Lehmann, L.~G. McCoy, T.~Miller, A.~Moreno, N.~Munch,
  D.~Restrepo, G.~Savova, R.~Umeton, J.~W. Gichoya, G.~S. Collins, K.~G.~M.
  Moons, L.~A. Celi, D.~S. Bitterman, The {TRIPOD-LLM} reporting guideline for
  studies using large language models, Nature Medicine 31~(1) (2025) 60--69.
\newblock \href {https://doi.org/10.1038/s41591-024-03425-5}
  {\path{doi:10.1038/s41591-024-03425-5}}.

\bibitem{reichenpfader2026}
D.~Reichenpfader, J.~Zaghir, E.~C{\'e}cilia-Joseph, B.~Delange, A.~Shaitarova,
  E.~Sylvestre, F.~Dennst{\"a}dt, B.~Zhang, D.~Teodoro, S.~Meystre,
  H.~M{\"u}ller, K.~Denecke, The consensus-based {CINEX} guideline for
  reporting clinical information extraction studies, Journal of the American
  Medical Informatics Association 33~(10) (2026) 2040--2050.
\newblock \href {https://doi.org/10.1093/jamia/ocag136}
  {\path{doi:10.1093/jamia/ocag136}}.

\bibitem{robertson2009}
S.~Robertson, H.~Zaragoza, The probabilistic relevance framework: {BM25} and
  beyond, Foundations and Trends in Information Retrieval 3~(4) (2009)
  333--389.
\newblock \href {https://doi.org/10.1561/1500000019}
  {\path{doi:10.1561/1500000019}}.

\bibitem{caramelProtocol}
{CARAMEL Consortium}, Proposal for a {CVD} personalized prevention programme in
  menopause (for women aged 40--60y) based on a 4-level risk stratification,
  unpublished consensus proposal, version 0.1, 20 October 2025. Study
  development source (2025).

\bibitem{insulinProtocol}
{Herzfeld Geriatric Medical Center}, Insulin treatment protocol for diabetes
  management, unpublished local Hebrew inpatient protocol, Gedera, Israel;
  English title translated from the supplied document. Updated 17 July 2022.
  Study development source (2022).

\bibitem{afOacProtocol}
{AF/OAC Flowchart}, Atrial fibrillation oral anticoagulation ({OAC}) protocol
  flowchart, updated time frame, unpublished workflow flowchart from a project
  of Prof. Yuval Shahar's research group, Ben-Gurion University of the Negev;
  obtained from Bruria Ben Shahar, who worked on the knowledge engineering of
  this protocol. Study development source (n.d.).

\bibitem{vanGelder2024}
I.~C. Van~Gelder, M.~Rienstra, K.~V. Bunting, R.~Casado-Arroyo, V.~Caso, H.~J.
  G.~M. Crijns, et~al., 2024 {ESC Guidelines} for the management of atrial
  fibrillation developed in collaboration with the {European Association for
  Cardio-Thoracic Surgery (EACTS)}, European Heart Journal 45~(36) (2024)
  3314--3414.
\newblock \href {https://doi.org/10.1093/eurheartj/ehae176}
  {\path{doi:10.1093/eurheartj/ehae176}}.

\bibitem{afShortProtocol}
{Herzfeld Geriatric Medical Center}, Approach to atrial fibrillation,
  unpublished local mixed Hebrew--English ward protocol, Gedera, Israel. Study
  evaluation source; see Supplementary Appendix A (n.d.).

\bibitem{acog2020}
{American College of Obstetricians and Gynecologists}, Gestational hypertension
  and preeclampsia: {ACOG Practice Bulletin, Number 222}, Obstetrics \&
  Gynecology 135~(6) (2020) e237--e260.
\newblock \href {https://doi.org/10.1097/AOG.0000000000003891}
  {\path{doi:10.1097/AOG.0000000000003891}}.

\bibitem{sainz2023}
O.~Sainz, J.~A. Campos, I.~Garc{\'\i}a-Ferrero, J.~Etxaniz, O.~Lopez~de
  Lacalle, E.~Agirre, {NLP} evaluation in trouble: On the need to measure {LLM}
  data contamination for each benchmark, in: Findings of the Association for
  Computational Linguistics: EMNLP 2023, 2023, pp. 10776--10787.
\newblock \href {https://doi.org/10.18653/v1/2023.findings-emnlp.722}
  {\path{doi:10.18653/v1/2023.findings-emnlp.722}}.

\end{thebibliography}

\clearpage
\appendix
\renewcommand{\thetable}{S\arabic{table}}
\renewcommand{\thefigure}{S\arabic{figure}}
\renewcommand{\theHtable}{supp.\arabic{table}}
\renewcommand{\theHfigure}{supp.\arabic{figure}}
\setcounter{table}{0}
\setcounter{figure}{0}

\begin{center}
{\Large\bfseries Supplementary material}
\end{center}

\section{Clinical source documents}\label{app:sources}

The two evaluation documents are identified in Section~\ref{sec:data}; neither is reproduced here. The experiments used prepared text rather than page images, so text extraction retains neither the original page layout nor image-only information without an extracted text counterpart. Quotations below keep the source wording; line breaks are normalized, omissions are marked [\ldots], and English translations of Hebrew words are given in square brackets.

\paragraph{Short atrial-fibrillation protocol} The undated document consists of an administrative cover and four clinical pages, written mainly in English, with Hebrew headings, notes and ward instructions. Table~\ref{tab:s-af} summarizes the clinical pages. The TSH row of the laboratory table gives the bands represented by the TSH concept and state in \ref{app:xml}: ``Norm values 0.27-4.20. between 4.20-10 is [Hebrew: follow-up]. 10 or higher is high''. The second step of the Hebrew ward workflow, represented by the Asbru plan in \ref{app:xml}, reads [in translation] ``performing an electrocardiogram to confirm the diagnosis''.

\begin{table}[htbp]
\centering\small
\caption{Content of the clinical pages of the short AF protocol, summarized.}
\label{tab:s-af}
\begin{tabularx}{\textwidth}{@{}>{\raggedright\arraybackslash}p{0.22\textwidth}>{\raggedright\arraybackslash}X@{}}
\toprule
Part & Content \\
\midrule
Assessment & Symptoms to assess: fatigue, dyspnea, dizziness and syncope. Vital signs to examine: saturation, blood pressure and heart rate. \\
Causes and triggers & Electrolyte and metabolic tests: potassium, calcium, magnesium, TSH and complete blood count. Cardiac causes: heart failure, valvular disease, coronary artery disease, hypertension and myocarditis. Non-cardiac causes: infection, alcohol, drugs, surgery and pulmonary embolism. \\
Treatment strategy & Non-vitamin-K oral anticoagulants: dabigatran, rivaroxaban and apixaban. Rate control, with a resting heart-rate goal that depends on symptoms: beta-blockers or non-dihydropyridine calcium-channel blockers first, digoxin as an alternative. Rhythm control for persistent symptoms: pharmacological cardioversion with flecainide or propafenone without structural heart disease, or with amiodarone in its presence. \\
Code tables & Local codes for the medications, laboratory tests, vital signs and diagnoses. The laboratory and vital-sign tables give normal ranges; the TSH row adds a follow-up band and a high band. \\
Dose tables & Standard and reduced doses, daily frequency and dose-reduction criteria for dabigatran, rivaroxaban, apixaban and edoxaban; indications and oral loading and maintenance doses for digoxin and amiodarone. \\
Ward workflow (Hebrew) & Numbered steps: starting treatment, with a check one week after admission to the ward; an electrocardiogram to confirm the diagnosis; drug treatment based on the patient's background and clinical state; continued treatment and dose adjustment after a senior physician's assessment; clinical and laboratory follow-up after a new treatment is started; re-evaluation after several months. \\
\bottomrule
\end{tabularx}
\end{table}

\paragraph{Pre-eclampsia/eclampsia guideline} The guideline was published in \emph{Obstetrics \& Gynecology} 99(1):159--167 \cite{acog2002}. Table~\ref{tab:s-pet} summarizes the parts that formed the acquisition input. The box that defines severe pre-eclampsia lists nine criteria, any one of which suffices; the first is ``Blood pressure of 160 mm Hg systolic or higher or 110 mm Hg diastolic or higher on two occasions at least 6 hours apart while the patient is on bed rest''. The level~A recommendations include ``Magnesium sulfate should be used for the prevention and treatment of seizures in women with severe preeclampsia or eclampsia.'' After listing the initial maternal laboratory tests, the guideline states: ``With mild disease and no progression, these tests can be repeated weekly. The tests should be repeated sooner if disease progression is questionable.''

\begin{table}[htbp]
\centering\small
\caption{Content of the PET guideline without its bibliography, summarized.}
\label{tab:s-pet}
\begin{tabularx}{\textwidth}{@{}>{\raggedright\arraybackslash}p{0.22\textwidth}>{\raggedright\arraybackslash}X@{}}
\toprule
Part & Content \\
\midrule
Background & Definitions of gestational hypertension, pre-eclampsia, eclampsia and superimposed pre-eclampsia. Two boxes give the criteria for pre-eclampsia and for severe pre-eclampsia. \\
Epidemiology and risk factors & Incidence and risk factors, including first pregnancy, multifetal gestation, previous pre-eclampsia, chronic hypertension, pregestational diabetes, obesity and maternal age of 35 years or older. \\
Pathophysiology & Vascular, hematologic, hepatic, neurologic, renal and fetal changes, including the HELLP syndrome of hemolysis, elevated liver enzymes and low platelet count. \\
Clinical considerations and recommendations & Screening; blood-pressure measurement; management of mild and severe disease, including fetal and maternal surveillance and the decision to deliver; outpatient management; magnesium sulfate for seizure prevention and antihypertensive treatment, with hydralazine and labetalol regimens; mode of delivery; anesthesia; management of eclampsia; invasive hemodynamic monitoring; prevention. \\
Summary of recommendations & Recommendations at evidence levels A, B and C. \\
\bottomrule
\end{tabularx}
\end{table}

\section{Detailed results per protocol and model}\label{app:tables}

Tables~\ref{tab:s-pre}--\ref{tab:s-cons} give the per-block values behind Table~\ref{tab:rq2} and the EQ1 results. Values are means of two outputs per row unless stated otherwise; generation cost is per output. All conditions are changes to the same sequential whole-source reference, with other settings fixed. Bold marks the highest mean for each quality measure within a protocol--model block.

\begin{table}[htbp]
\centering\small\setlength{\tabcolsep}{4pt}
\caption{Source preannotation (RQ2a). The one-time GPT-5.4 attention-map preparation cost is excluded.}
\label{tab:s-pre}
\begin{tabularx}{\textwidth}{>{\raggedright\arraybackslash}Xrrrr}
\toprule
Setting & Completeness (\%) & Structural (\%) & Clinical (\%) & Cost (US\$) \\
\midrule
\multicolumn{5}{l}{\textit{AF; GPT-5.4 mini}} \\
Sequential reference & 89.7 & 99.3 & 92.7 & 0.437 \\
Automatic preannotation & \textbf{90.8} & \textbf{100.0} & \textbf{95.2} & 0.537 \\
GPT-5.4 preannotation & 88.5 & 99.5 & 94.4 & 0.569 \\
\addlinespace
\multicolumn{5}{l}{\textit{AF; Gemini 3.7 Flash}} \\
Sequential reference & 88.5 & \textbf{100.0} & 80.2 & 0.189 \\
Automatic preannotation & 88.5 & 99.4 & \textbf{86.6} & 0.298 \\
GPT-5.4 preannotation & \textbf{89.7} & 98.7 & 83.9 & 0.327 \\
\addlinespace
\multicolumn{5}{l}{\textit{PET; GPT-5.4 mini}} \\
Sequential reference & 79.4 & \textbf{100.0} & 92.8 & 0.670 \\
Automatic preannotation & \textbf{85.8} & 97.8 & \textbf{94.1} & 1.397 \\
GPT-5.4 preannotation & 80.3 & 97.8 & 93.7 & 0.706 \\
\addlinespace
\multicolumn{5}{l}{\textit{PET; Gemini 3.7 Flash}} \\
Sequential reference & 69.3 & 91.8 & \textbf{83.4} & 0.223 \\
Automatic preannotation & \textbf{75.2} & \textbf{100.0} & 80.2 & 1.065 \\
GPT-5.4 preannotation & 67.4 & \textbf{100.0} & 82.7 & 0.304 \\
\bottomrule
\end{tabularx}
\end{table}

\begin{table}[htbp]
\centering\small\setlength{\tabcolsep}{4pt}
\caption{Worked examples and domain retrieval (RQ2b), two separate changes to the sequential reference.}
\label{tab:s-ex}
\begin{tabularx}{\textwidth}{>{\raggedright\arraybackslash}Xrrrr}
\toprule
Setting & Completeness (\%) & Structural (\%) & Clinical (\%) & Cost (US\$) \\
\midrule
\multicolumn{5}{l}{\textit{AF; GPT-5.4 mini}} \\
Sequential reference & 89.7 & 99.3 & \textbf{92.7} & 0.437 \\
Compact examples & 87.4 & \textbf{100.0} & 89.5 & 0.430 \\
Domain retrieval & \textbf{90.8} & \textbf{100.0} & 91.1 & 0.441 \\
\addlinespace
\multicolumn{5}{l}{\textit{AF; Gemini 3.7 Flash}} \\
Sequential reference & \textbf{88.5} & \textbf{100.0} & 80.2 & 0.189 \\
Compact examples & 87.4 & \textbf{100.0} & 82.5 & 0.183 \\
Domain retrieval & 85.6 & \textbf{100.0} & \textbf{85.7} & 0.170 \\
\addlinespace
\multicolumn{5}{l}{\textit{PET; GPT-5.4 mini}} \\
Sequential reference & 79.4 & \textbf{100.0} & 92.8 & 0.670 \\
Compact examples & 81.7 & 99.2 & 91.9 & 0.723 \\
Domain retrieval & \textbf{83.5} & 99.2 & \textbf{96.5} & 0.609 \\
\addlinespace
\multicolumn{5}{l}{\textit{PET; Gemini 3.7 Flash}} \\
Sequential reference & 69.3 & 91.8 & \textbf{83.4} & 0.223 \\
Compact examples & 72.0 & \textbf{100.0} & 80.6 & 0.216 \\
Domain retrieval & \textbf{75.2} & \textbf{100.0} & 83.3 & 0.249 \\
\bottomrule
\end{tabularx}
\end{table}

\begin{table}[htbp]
\centering\small\setlength{\tabcolsep}{4pt}
\caption{PET concept-discovery segmentation (RQ2c). Concept discovery uses the whole source or the stated segment length; later stages retain the complete source.}
\label{tab:s-seg}
\begin{tabularx}{\textwidth}{>{\raggedright\arraybackslash}Xrrrr}
\toprule
Setting & Completeness (\%) & Structural (\%) & Clinical (\%) & Cost (US\$) \\
\midrule
\multicolumn{5}{l}{\textit{PET; GPT-5.4 mini}} \\
Sequential reference & 79.4 & \textbf{100.0} & 92.8 & 0.670 \\
4,000-character discovery & \textbf{94.5} & 51.2 & 92.6 & 1.330 \\
8,000-character discovery & 90.4 & 54.4 & \textbf{94.9} & 1.160 \\
\addlinespace
\multicolumn{5}{l}{\textit{PET; Gemini 3.7 Flash}} \\
Sequential reference & 69.3 & \textbf{91.8} & 83.4 & 0.223 \\
4,000-character discovery & \textbf{88.1} & 57.7 & \textbf{89.9} & 0.572 \\
8,000-character discovery & 83.5 & 57.9 & 87.3 & 0.370 \\
\bottomrule
\end{tabularx}
\end{table}

\begin{table}[htbp]
\centering\small\setlength{\tabcolsep}{3pt}
\caption{Paired guarded repair (RQ2d) of the exact sequential-reference and compact-example parents. Each value shows the mean before $\rightarrow$ after repair across the same two outputs. Cost is the additional repair request only.}
\label{tab:s-repair}
\begin{tabularx}{\textwidth}{>{\raggedright\arraybackslash}Xrrrr}
\toprule
Parent & Completeness (\%) & Structural (\%) & Clinical (\%) & Added cost (US\$) \\
\midrule
\multicolumn{5}{l}{\textit{AF; GPT-5.4 mini}} \\
Reference & 89.7 $\rightarrow$ 89.7 & 99.3 $\rightarrow$ 99.3 & 92.7 $\rightarrow$ 92.7 & 0.083 \\
Compact & 87.4 $\rightarrow$ 87.4 & 100.0 $\rightarrow$ 100.0 & 89.5 $\rightarrow$ 89.5 & 0.089 \\
\addlinespace
\multicolumn{5}{l}{\textit{AF; Gemini 3.7 Flash}} \\
Reference & 88.5 $\rightarrow$ 88.5 & 100.0 $\rightarrow$ 100.0 & 80.2 $\rightarrow$ 80.2 & 0.082 \\
Compact & 87.4 $\rightarrow$ 87.4 & 100.0 $\rightarrow$ 100.0 & 82.5 $\rightarrow$ 82.5 & 0.082 \\
\addlinespace
\multicolumn{5}{l}{\textit{PET; GPT-5.4 mini}} \\
Reference & 79.4 $\rightarrow$ 79.4 & 100.0 $\rightarrow$ 100.0 & 92.8 $\rightarrow$ 92.8 & 0.109 \\
Compact & 81.7 $\rightarrow$ 81.7 & 99.2 $\rightarrow$ 99.2 & 91.9 $\rightarrow$ 91.9 & 0.117 \\
\addlinespace
\multicolumn{5}{l}{\textit{PET; Gemini 3.7 Flash}} \\
Reference & 69.3 $\rightarrow$ 69.3 & 91.8 $\rightarrow$ 100.0 & 83.4 $\rightarrow$ 83.4 & 0.100 \\
Compact & 72.0 $\rightarrow$ 72.0 & 100.0 $\rightarrow$ 100.0 & 80.6 $\rightarrow$ 80.6 & 0.093 \\
\bottomrule
\end{tabularx}
\end{table}

\begin{table}[htbp]
\centering\small\setlength{\tabcolsep}{4pt}
\caption{Exploratory semantic consolidation (EQ1): unattended consolidation of the first A1 repetition for each protocol and model, four matched pairs. Arrows show original-to-consolidated values; every proposed merge was applied without filtering.}
\label{tab:s-cons}
\begin{tabularx}{\textwidth}{>{\raggedright\arraybackslash}Xrrrr}
\toprule
Protocol; model & Entities & Completeness (\%) & Structural (\%) & Clinical (\%) \\
\midrule
AF; GPT-5.4 mini & 116 $\rightarrow$ 90 & 87.4 $\rightarrow$ 87.4 & 100.0 $\rightarrow$ 100.0 & 92.5 $\rightarrow$ 92.5 \\
AF; Gemini 3.7 Flash & 105 $\rightarrow$ 82 & 89.7 $\rightarrow$ 89.7 & 100.0 $\rightarrow$ 100.0 & 85.5 $\rightarrow$ 85.5 \\
PET; GPT-5.4 mini & 177 $\rightarrow$ 145 & 87.2 $\rightarrow$ 87.2 & 100.0 $\rightarrow$ 100.0 & 90.0 $\rightarrow$ 90.0 \\
PET; Gemini 3.7 Flash & 130 $\rightarrow$ 112 & 70.6 $\rightarrow$ 70.6 & 88.5 $\rightarrow$ 86.6 & 80.9 $\rightarrow$ 80.9 \\
\bottomrule
\end{tabularx}
\end{table}

\section{Examples of acquired TAK and Asbru XML}\label{app:xml}

These examples are retained model outputs that illustrate the representation and its dependencies; they are not independently certified clinical definitions. The TAK examples were selected from an archived AF/GPT-5.4 mini acquisition output after consolidation and repair, and the Asbru examples from archived informed-authoring GPT-5.4 mini libraries for AF and PET. Shortened listings identify omissions; omitted elements must not be interpreted as absent from the original output.

\paragraph{A raw TAK concept and a dependent state} The AF source lists TSH among the investigations and gives reference and follow-up bands. The first listing represents TSH as a raw numeric concept. The unit, broad numeric domain and persistence fields are part of the authored representation and its construction conventions; their presence in XML does not by itself establish that they were explicitly stated in the protocol or clinically verified. The \texttt{temporal-semantic} element holds the schema's default values, and the zero \texttt{good-before} and \texttt{good-after} durations follow the convention for unspecified persistence; they do not assert that a TSH value has no validity period.

\begin{lstlisting}
<?xml version="1.0" encoding="UTF-8"?>
<numeric-raw-concept id="9" name="TSH" concept-type="raw-numeric">
  <categories />
  <standard-terms />
  <synonyms />
  <temporal-semantic downward-hereditary="true" forward="true" backward="true"
      solid="true" concatenable="true" gestalt="true" />
  <clippers />
  <numeric-allowed-values output-type="numeric" min-value="0" max-value="1000"
      units="mIU/L" scale="ratio">
    <persistence>
      <global-persistence granularity="second" behavior="pos-pos">
        <interpolation-table>
          <rows><row><columns><column>0</column></columns></row></rows>
        </interpolation-table>
      </global-persistence>
      <local-persistence>
        <good-before value="0" granularity="hour" />
        <good-after value="0" granularity="hour" />
      </local-persistence>
    </persistence>
  </numeric-allowed-values>
</numeric-raw-concept>
\end{lstlisting}

The dependent state uses \texttt{derived-from-id} to refer to the concept's identifier, \texttt{9}, and supplies classification rules; the excerpt shows its high-value branch. The numeric comparisons, boundary inclusion and output label jointly determine its meaning, so a syntactically valid reference to the wrong concept would remain a semantic error.

\begin{lstlisting}
<!-- Excerpt: other branches and metadata omitted. -->
<state id="1003" name="TSH_INTERPRETATION_STATE" concept-type="state">
  <derived-from><derived-from-id>9</derived-from-id></derived-from>
  <mapping-function rank-selection-criteria="min">
    <mapping-functions-to-values>
      <mapping-function-2-value order="3" value="High (&gt;=10 mIU/L)">
        <evaluation-tree data-type="logical-function">
          <logical-function logical-operator="and">
            <operands>
              <operand data-type="comparison-function">
                <comparison-function comparison-operator="bigger-equal">
                  <left data-type="concept-id-allowed-values">
                    <concept-id-allowed-values id="9" /></left>
                  <right data-type="double"><double>10</double></right>
                </comparison-function>
              </operand>
              <operand data-type="comparison-function">
                <comparison-function comparison-operator="smaller">
                  <left data-type="concept-id-allowed-values">
                    <concept-id-allowed-values id="9" /></left>
                  <right data-type="double"><double>1000</double></right>
                </comparison-function>
              </operand>
            </operands>
          </logical-function>
        </evaluation-tree>
      </mapping-function-2-value>
    </mapping-functions-to-values>
  </mapping-function>
  <!-- Output values and persistence omitted. -->
</state>
\end{lstlisting}

\paragraph{A procedural Asbru plan} The short AF protocol includes an instruction to perform an electrocardiogram (ECG) to establish the diagnosis. The retained plan expresses a procedure activation inside a single-action body. The \texttt{isMandatory} attribute participates in the plan's completion semantics; it must not be read as a graded strength of clinical recommendation.

\begin{lstlisting}
<!-- Excerpt: structured-text fields and the procedure's Hebrew text
     attribute are omitted for readability. -->
<hybrid-asbru-plan id="p008" name="ECG to prove diagnosis">
  <!-- Guideline knowledge and intentions omitted. -->
  <conditions/>
  <plan-body>
    <semi-formal-plan-body>
      <single-action isMandatory="true">
        <plan-activation>
          <procedure name="Electrocardiogram for diagnosis" glID="local:body.step"/>
        </plan-activation>
      </single-action>
    </semi-formal-plan-body>
  </plan-body>
</hybrid-asbru-plan>
\end{lstlisting}

\paragraph{A repeating Asbru plan} The PET guideline states that, with mild disease and no progression, maternal laboratory tests can be repeated weekly, and that they should be repeated sooner if progression is questionable. The retained plan expresses the first part as a cyclical plan whose body repeats a procedure activation with a calendar periodicity of one week. The applicability condition is kept as source text in a filter precondition rather than as an executable TAK expression. The original file also records what the representation could not express: earlier repetition when progression is questionable, which a fixed weekly cycle cannot encode.

\begin{lstlisting}
<!-- Excerpt: guideline-knowledge and structured-text fields are omitted. -->
<hybrid-asbru-plan id="p028" name="Weekly repeat maternal laboratory tests">
  <conditions>
    <filter-precondition>
      <!-- Retained as source text: "With mild disease and no progression" -->
    </filter-precondition>
  </conditions>
  <plan-body>
    <semi-formal-plan-body>
      <cyclical-plan>
        <cyclical-step-details>
          <cyclical-step>
            <plan-activation>
              <procedure name="Repeat maternal laboratory tests"
                  text="these tests can be repeated weekly" glID="local:body.step"/>
            </plan-activation>
          </cyclical-step>
        </cyclical-step-details>
        <repeat-specification>
          <periodicity>
            <calendary-periodicity time-unit="weeks" periodicity-value="1"/>
          </periodicity>
        </repeat-specification>
      </cyclical-plan>
    </semi-formal-plan-body>
  </plan-body>
</hybrid-asbru-plan>
\end{lstlisting}

\section{Review interface}\label{app:ui}

\begin{figure}[htbp]
\centering
\includegraphics[width=\textwidth]{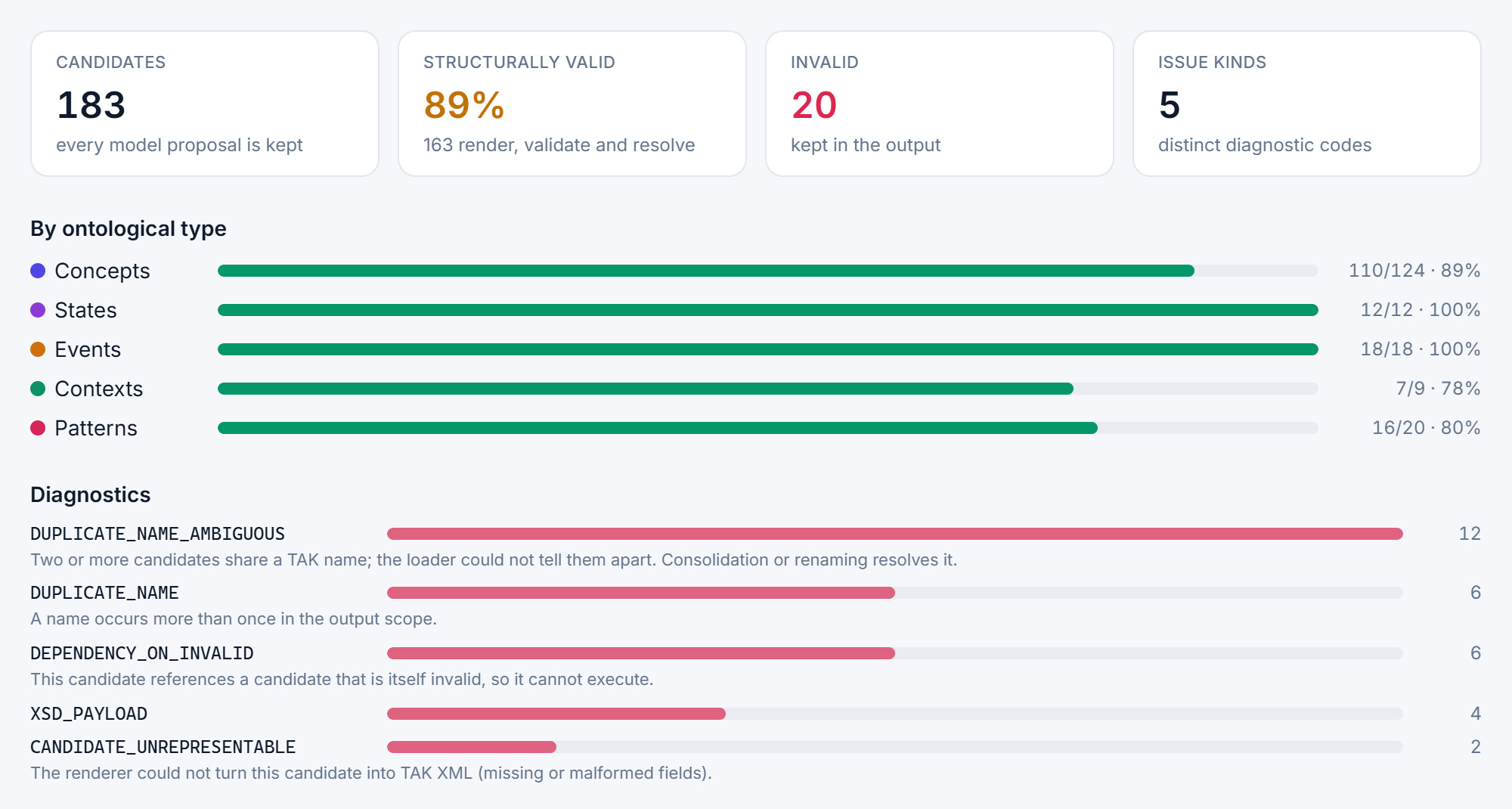}
\caption{Structural validation summary of one PET output of the combined pipeline (GPT-5.4 mini). Of the 183 retained candidates, 163 render, validate against the TAK XSD and resolve their dependencies; the remaining 20 stay in the denominator, grouped by diagnostic code. Ambiguous duplicate names and dependencies on invalid candidates account for most failures.}
\label{fig:ui-validation}
\end{figure}

\begin{figure}[htbp]
\centering
\includegraphics[width=\textwidth,height=0.62\textheight,keepaspectratio]{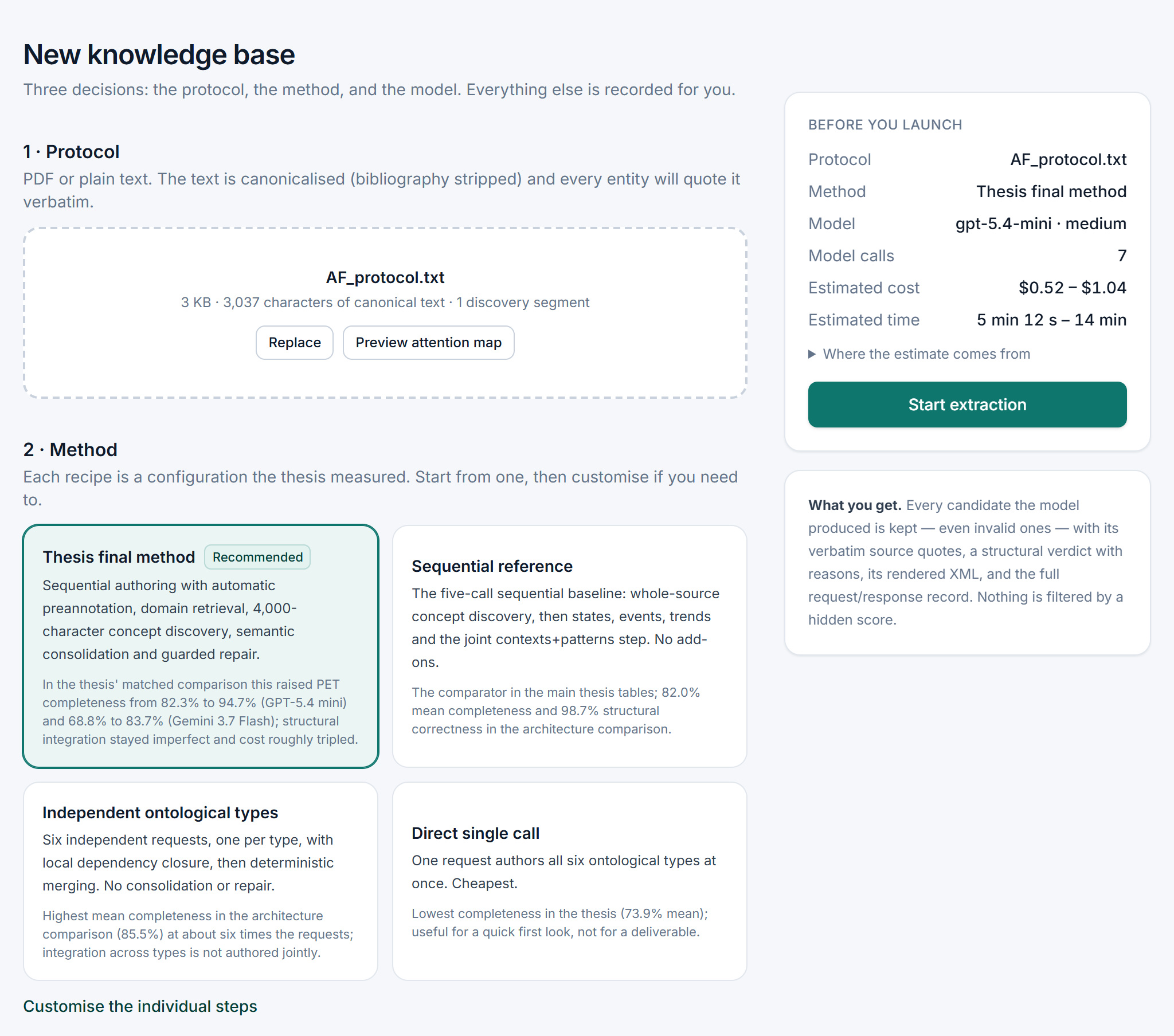}
\caption{Run configuration in the acquisition tool. Recipe cards and individual switches expose the compared techniques; the summary shows planned request counts and cost and time estimates.}
\label{fig:ui-config}
\end{figure}

Fig.~\ref{fig:ui-validation} shows the structural validation summary of one final-comparison PET output, and Fig.~\ref{fig:ui-config} the run-configuration screen that exposes the compared techniques.

\end{document}